%% file: iclr2027_conference.tex
\documentclass{article} % For LaTeX2e
\usepackage{iclr2027_conference,times}
\usepackage{graphicx} 
\usepackage{amsmath}
\usepackage{amsthm}
\usepackage{booktabs}
\newtheorem{theorem}{Theorem}
\usepackage{algorithm}
\usepackage{algorithmic}
\usepackage{multirow}
\usepackage{comment}

\input{math_commands.tex}

\usepackage{hyperref}
\usepackage{url}

\title{Learning to Backpropagate via \\Coupled Direct Feedback Dynamics}

\author{Davide Casnici, Martin Lefebvre, Marco Apolinario, Justin Dauwels \& Charlotte Frenkel \\
Department of Microelectronics\\
Delft University of Technology\\
Delft, The Netherlands\\
\texttt{\{D.Casnici,M.Lefebvre,M.ApolinarioLainez,}\\
\texttt{J.H.G.Dauwels,C.Frenkel\}@tudelft.nl}
}
\iclrfinalcopy % Uncomment for camera-ready version, but NOT for submission.
\begin{document}

\maketitle
\lhead{Direct Feedback Propagation}

\begin{abstract}
Direct feedback alignment (DFA) has been proposed as a local-learning alternative to backpropagation (BP), projecting errors directly to each layer via fixed, random feedback connections, overcoming the backward locking imposed by BP's sequential backward pass. However, DFA exhibits limited performance compared to BP, primarily because its feedback connections remain fixed and cannot adapt to the evolving forward connections, reducing credit-assignment accuracy in deeper networks. In this work, we present direct feedback propagation (DFP), which addresses this limitation by introducing local losses on the feedback connections that induce learning dynamics whose time-varying equilibrium coincides with the chain of transposed forward weights. We theoretically and empirically demonstrate that, under a separation of timescales between fast feedback and slower forward dynamics, the feedback connections track this equilibrium throughout training. This yields exact BP gradients in the linear regime and an exactly quantifiable, bounded error in the nonlinear one, substantially improving gradient alignment over DFA. The nonlinear regime's error is bounded by the largest singular value of the forward weights, and controlled through DFP's orthogonality loss on them, also implicitly regularizing the feedback pathway. Furthermore, unlike recent feedback-learning rules, DFP's feedback update is independent of the forward pass and can run in parallel with it. We show that DFP achieves the best performance among direct feedback methods across all evaluated settings, surpassing the best method by margins ranging from $4.9\%$ absolute accuracy on ResNet-20 to more than $9.8\%$ on VGG-9 and VGG-11 networks, while achieving update locality and enabling training speedups compared to BP.
\end{abstract}

\section{Introduction}
\label{sec:intro}
\begin{figure}
  \centering \includegraphics[width=0.85\textwidth]{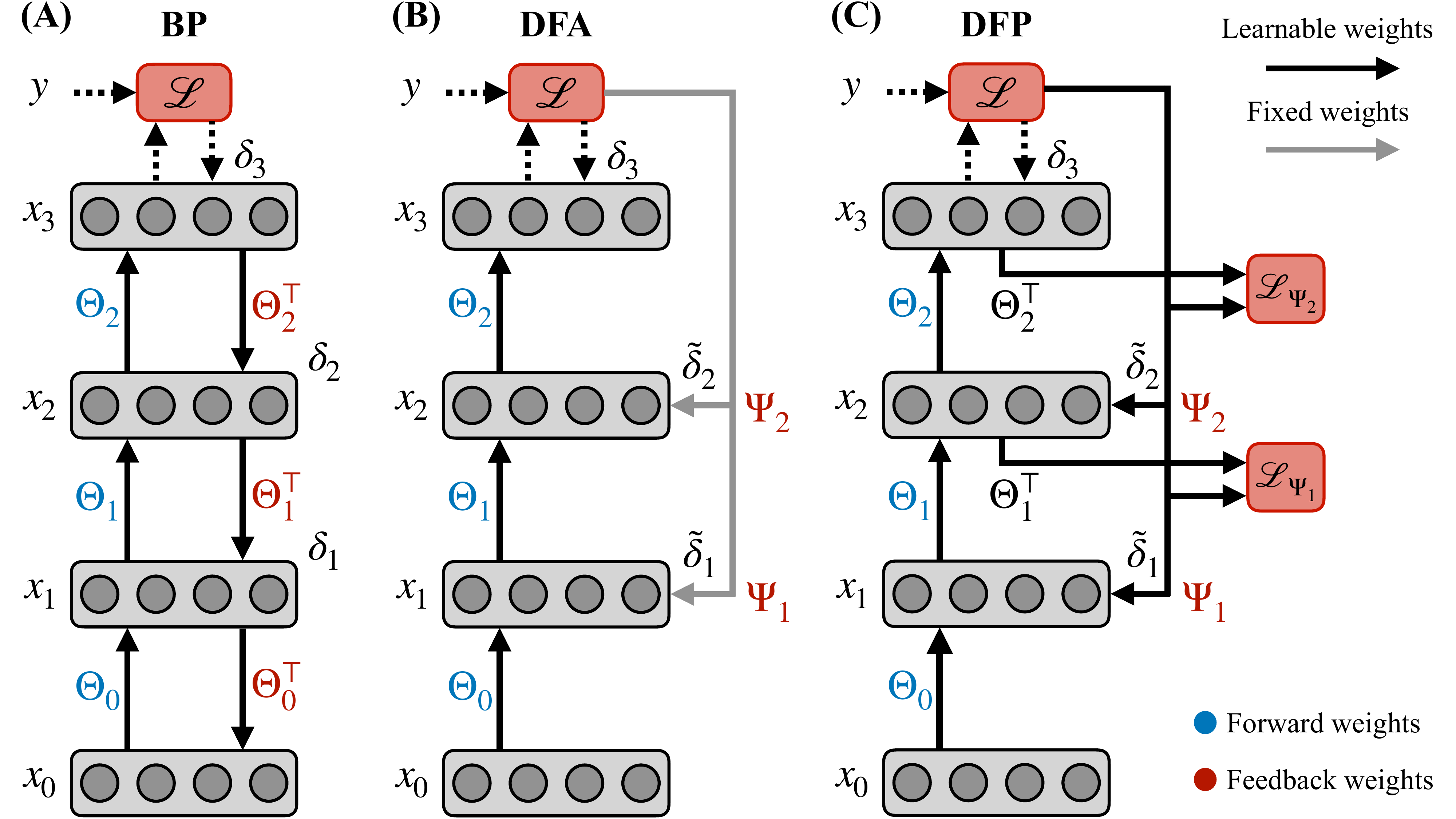}
    \caption{Schematic representations of different neural credit assignment algorithms. Red squares at the top of each schematic represent the global loss. (A)~The iterative, sequential feedback of backpropagation (BP). (B)~Direct feedback alignment (DFA), which addresses both the backward locking and weight transport issues inherent to BP through direct feedback connections. (C)~The proposed direct feedback propagation (DFP) method, which reintroduces weight transposes and leverages them to learn the feedback matrices via the local losses \(\mathcal{L}_{\Psi_\ell}\), represented by the red squares to the right of the hidden layers. The resulting learned pathways converge to linear-exact and nonlinear-approximate BP feedback pathways.}
\label{fig:neural_circuits}
\end{figure}

Backpropagation (BP) of the error \citep{linnainmaa1976taylor, rumelhart1986learning, WerbosBP} is the current standard for training deep neural networks, enabling impressive results in several domains, ranging from natural language processing \citep{hochreiter1997long, vaswani2017attention} to computer vision \citep{cirecsan2013mitosis, simonyan2015very, he2016deep}. However, BP depends on a global error signal that has to be sequentially propagated backward throughout the network's layers, as illustrated in Figure~\ref{fig:neural_circuits}(A). This has raised concerns both about its direct implementation in the brain \citep{whittington2019theories, lillicrap2019backpropagation, ellenberger2025backpropagation} and about its efficiency for hardware implementations \citep{mostafa2018deep,frenkel2023bottom}. In particular, the backward pass of BP relies on the exact transpose of the forward weight matrices to propagate error signals, a requirement known as the \textit{weight transport} problem. In addition, its strictly sequential nature causes \textit{backward locking}, forcing each layer to wait for the signals of all subsequent layers before updating. These problems are often cited as a primary source of biological implausibility for BP \citep{lillicrap2014random, nokland2016direct, akrout2019deep, ororbia2023brain}. Its locking mechanism also prevents effective layer-wise parallelism, resulting in a computational bottleneck \citep{jaderberg2017decoupled, ororbia2023brain, frenkel2023bottom}. 

Direct feedback alignment (DFA) has been proposed as an alternative algorithm to train deep neural networks, directly addressing both the weight transport and backward locking issues \citep{nokland2016direct}. Rather than sequentially propagating gradients, DFA employs fixed, random feedback matrices to directly project the output error to all hidden layers, as shown in Figure~\ref{fig:neural_circuits}(B). This shift in the error propagation mechanism results in a local learning rule for the forward weights. By relying on direct error projection, each layer updates independently, using only neural activity information from adjacent neurons and the error signal delivered by its feedback connection. However, DFA scales poorly to deeper architectures and more complex datasets, lagging far behind BP in classification performance \citep{webster2021learning, caillon2026scaling}. This limitation is mainly due to its fixed feedback connections, which cannot adapt to better guide the updates of the evolving forward weights during learning. 

In this work, we introduce direct feedback propagation (DFP), using the forward weights to locally learn feedback connections while preserving backward-locking-free forward weight updates. This is illustrated in Figure~\ref{fig:neural_circuits}(C), where, similarly to DFA, DFP's feedback matrices deliver gradient proxies to the forward weights in parallel. Layer-wise losses drive each feedback matrix to match the product of the transposed forward weights and the feedback matrix of the next layer. This induces coupled learning dynamics where feedback connections evolve on a faster timescale and track a time-varying equilibrium corresponding to the slowly evolving chain of transposed forward weights. In the linear regime, that is, when the activation functions reduce to the identity, this equilibrium yields the exact gradient mapping of BP. In the nonlinear regime, when nonlinear activation functions are applied, it approximates that mapping up to the local activation Jacobians. To achieve this, DFP compromises on weight transport by introducing it in its feedback update, but, importantly, not in the error transmission itself, which is always delivered through the learned feedback matrices. Each forward weight enters only the local update of its corresponding feedback matrix, preserving locality in both forward and feedback weight updates. The result is a direct feedback algorithm that scales to deeper networks and more complex datasets significantly better than DFA. Our contributions are summarized as follows:

\begin{itemize}
    \item We introduce DFP, a direct feedback algorithm coupling feedback and forward weight updates, resulting in feedback learning dynamics whose equilibrium corresponds to the chain of transposed forward weights. We prove that, under a separation of timescales, the feedback connections track this equilibrium, recovering exact BP gradients in the linear regime. Furthermore, we derive a closed-form expression of the exact error with respect to BP in the nonlinear regime and an upper bound on its norm (Section~\ref{sec:method}, Appendices~\ref{app:convergence} and~\ref{app:nonlinear_error}).
    \item We demonstrate that DFP achieves the best performance among direct feedback methods across all evaluated architectures and datasets, narrowing the gap with BP while achieving local and parallelizable learning (Section~\ref{sec:results}, Appendix~\ref{app:add_results}).
    \item We benchmark a model-parallel DFP against a data-parallel BP implementation, each using its best result on one or four H100 GPUs, showing that DFP trains faster in almost all evaluated configurations, with speedups of up to $3.7\times$ (Section~\ref{sec:results}). We further analyze its memory and data-movement trade-offs, also against model-parallel BP (Appendix~\ref{app:add_results}).
\end{itemize}

\section{Background and Related Works}
\label{sec:background}

\subsection{Backpropagation}
\label{sec:BP}
Consider a feedforward network \( f_\Theta : \mathbb{R}^{d_0} \rightarrow \mathbb{R}^{d_L} \) of depth \(L\), parameterized by weight matrices \( \Theta_\ell \in \mathbb{R}^{d_{\ell+1} \times d_\ell} \), \(\ell \in \{0, \dots, L-1\}\), with an element-wise activation \(\phi\) and a linear output layer, as illustrated in Figure~\ref{fig:neural_circuits}(A). Each layer computes the pre-activation \(\hat{x}_{\ell} = \Theta_{\ell-1} x_{\ell-1}\) and the activity \(x_{\ell} = \phi(\hat{x}_{\ell})\), so that the forward pass is given by
\begin{equation}
x_L = \Theta_{L-1}\,\phi\Bigl(\Theta_{L-2}\,\phi\bigl(\cdots\,\phi(\Theta_1\,\phi(\Theta_0 x_0))\cdots\bigr)\Bigr),
\end{equation}
with bias terms kept implicit for notational simplicity. Given a target \(y \in \mathbb{R}^{d_L}\), we consider the squared-error loss
\begin{equation}
    \mathcal{L} = \frac{1}{2}\|x_L - y\|_2^2.
\label{eq:lse}
\end{equation}
Backpropagation computes the loss gradients with respect to the pre-activations \(\delta_\ell = \partial \mathcal{L} / \partial \hat{x}_\ell\) through the following recursion:
\begin{equation}
    \delta_\ell =
\begin{cases}
x_L - y & \text{if } \ell = L, \\
\phi'(\hat{x}_\ell) \odot \Theta_\ell^\top \delta_{\ell+1} & \text{otherwise}
\end{cases}
\quad \Longleftrightarrow \quad
\delta_\ell = \left( \prod_{i=\ell}^{L-1} \phi'(\hat{x}_i) \odot \Theta_i^\top \right) \delta_L,
\label{eq:prod_nonlinear_bp}
\end{equation}
where \(\odot\) denotes the element-wise product between the diagonal of the activation Jacobian and the transposed weight matrix\footnote{Since the activation functions are applied element-wise, their Jacobians are diagonal and can be represented by the vector \(\phi'(\hat{x}_\ell) \in \mathbb{R}^{d_\ell}\) of their diagonal entries. We use the Hadamard product with a matrix to specify element-wise multiplication with each of the matrix's columns.}. The parameters are then updated by gradient descent,
\begin{equation}
    \Delta \Theta_\ell = -\eta_\Theta \left( \delta_{\ell+1} x_\ell^\top \right),
\end{equation}
with forward learning rate \(\eta_\Theta\). 

\subsection{Direct Feedback Alignment}
DFA introduces fixed random feedback matrices, denoted by \(\Psi_\ell \in \mathbb{R}^{d_\ell \times d_L}\), directly connecting the output layer to every hidden layer, as illustrated in Figure~\ref{fig:neural_circuits}(B). Instead of iteratively propagating the gradient backward from the output of the network, as done by BP (see \Eqref{eq:prod_nonlinear_bp}), DFA directly computes the pre-activation neural activity gradient using a BP gradient surrogate
\begin{equation}
    \tilde{\delta}_\ell = \phi'(\hat{x}_\ell) \odot \left(\Psi_\ell \delta_L\right),
\label{eq:dfa-surrogate}
\end{equation}
with \(\Psi_L = I\), resulting in the following update rule for the forward weights:
\begin{equation}
    \Delta \Theta_\ell = -\eta_\Theta \left( \tilde{\delta}_{\ell+1} x_\ell^\top \right).
\label{eq:dfa-update}
\end{equation}
This update rule is local, as all the information required for the weight update comes from layers that are now directly connected, thanks to the feedback weights \(\Psi_\ell\).

\subsection{Related Work}
\label{sec:related-work}
Beyond DFA's fixed random feedback, other methods learn the feedback connections locally. Direct Kolen--Pollack (DKP) \citep{webster2021learning} proposes to learn the feedback matrices with an update rule inspired by the works of \citet{kolen1994backpropagation} and \citet{akrout2019deep}, relying on the neural activity and the output error. Interestingly, in the linear case, this approach drives the feedback connections toward the chain of transposed forward weights, as in DFP's feedback dynamics, but with the recursion distorted by the Moore--Penrose pseudoinverse \citep{casnici2026accelerated}. A more recent approach, namely Gradient-Aligned Projected Error (GrAPE) \citep{caillon2026scaling}, computes a rank-1 estimate of the Jacobian of the network output with respect to each layer's activity via forward-mode Jacobian-vector products (JVPs), and learns each feedback matrix by minimizing a local cosine-similarity loss with the corresponding estimated Jacobian. Local alignment support (LAS) modules \citep{yang2024direct} instead learn the feedback matrices as the transposes of single-layer local networks trained to reproduce the network output from each layer's activity. In contrast to DFP, all three updates depend on the neural activities, and thus on the network's forward pass. A separate line of work is taken by direct random target projection (DRTP) \citep{frenkel2021learning}, which keeps the feedback connections fixed, as in DFA, but projects the target vector rather than the output gradient. This yields a more efficient but less scalable learning rule that applies only to supervised classification, where the target serves as a proxy for the sign of the error. Complementary to these methods, sparse connections \citep{crafton2019direct}, binary matrices \citep{han2019efficient}, and low-rank factorizations \citep{roy2026feedback} have been proposed to improve memory and computational efficiency of the feedback pathway itself, forming directions orthogonal to ours. 

A related line of work decouples training at the level of blocks of layers, either through local variational losses \citep{kappelvariational} or auxiliary classification losses \citep{cheng2024unlocking}. However, both still backpropagate errors within each block. DFP instead removes the backward pass entirely, achieving layer-level locality with updates that provably track the (linear) BP gradients of the global loss. On the deployment side, BP-free post-training quantization \citep{zhang2025comq} compresses already-trained networks, a complementary direction that applies to DFP-trained models as well.

Finally, direct feedback methods belong to the broader family of BP-free training algorithms, which also includes forward-only approaches. The Forward-Forward algorithm \citep{hinton2022forward} trains each layer without relying on a global error signal, using instead a layer-wise goodness measure evaluated over positive and negative forward passes. Besides, PEPITA \citep{dellaferrera2022error} uses the global error to modulate the input to a second forward pass, a mechanism shown by \citet{srinivasan2024forward} to implement a form of adaptive feedback alignment. More recently, FOTON \citep{caillon2025forward} has been proposed to overcome some limitations of these forward-only algorithms by constraining the forward weights to be orthogonal, thereby obtaining a forward-only rule equivalent to BP for linear orthogonal networks. This finding resonates with the principled role that orthogonality plays in DFP's alignment with BP. In contrast to these approaches, DFP requires only a single forward pass per update. It delivers the global error directly to every layer through its feedback connections, providing exact BP gradients in the linear regime regardless of the network's orthogonality, and explicitly bounded deviations in the nonlinear one.

\section{Methodology}
\label{sec:method}
Considering \Eqref{eq:prod_nonlinear_bp} in the linear case, that is, with \( \phi \) being the identity function, we define the linear BP mapping from the output gradient \( \delta_L \) to the gradient \( \delta_\ell \) of an arbitrary layer \(\ell\) as
\begin{equation}
    \Psi^\star_\ell =  \prod_{i=\ell}^{L-1} \Theta_i^\top \quad \Longleftrightarrow \quad
    \Psi^\star_\ell = \Theta_\ell^\top \Psi^\star_{\ell+1},
\label{eq:psi_star}
\end{equation}
where at the last layer we have \(\Psi^\star_L = I\), with \(I\) being the identity matrix.
Since a composition of linear maps can be expressed with a single matrix, each feedback connection \(\Psi_\ell\) can, in principle, represent the entire chain \(\Psi^\star_\ell\). We exploit this property to address DFA's primary limitation, letting the otherwise fixed feedback connections track the evolving forward weights and thereby match the feedback pathway of linear BP exactly. To this end, we introduce layer-wise loss functions $\mathcal{L}_{\Psi_\ell}$ on the feedback matrices, as illustrated in Figure~\ref{fig:neural_circuits}(C), defined as
\begin{equation}
\mathcal{L}_{\Psi_\ell} = \frac{1}{2} \| \Psi_\ell - \Theta_\ell^\top \Psi_{\ell+1} \|^2_F,
\label{eq:psi-loss}
\end{equation}
where the feedback matrix at the output is fixed to the identity matrix \(\Psi_L = I\). Importantly, the squared Frobenius norm loss $\mathcal{L}_{\Psi_\ell}$ considers only its own $\Psi_\ell$ as the free variable, so that no gradient propagates to the other layers. By letting the feedback matrices' dynamics evolve to minimize their layer-wise loss \( \mathcal{L}_{\Psi_\ell} \), we obtain DFP's feedback weight update rule:
\begin{equation}
    \Delta \Psi_\ell = -\eta_{\Psi} \nabla_{\Psi_\ell} \mathcal{L}_{\Psi_\ell},
\end{equation}
where \(\eta_{\Psi}\) corresponds to the feedback learning rate, and the gradient \(\nabla_{\Psi_\ell} \mathcal{L}_{\Psi_\ell}\) is equal to
\begin{equation}
\frac{\partial \mathcal{L}_{\Psi_\ell}}{\partial \Psi_\ell}  =\Psi_\ell - \Theta_\ell^\top \Psi_{\ell+1}.
\label{eq:psi-loss-expected-grad}
\end{equation}
This gradient involves only the weights \(\Theta_\ell\), \(\Psi_{\ell}\), and \(\Psi_{\ell+1}\), and no activity or error information, making the feedback update independent of the forward pass and executable in parallel with it. As \Eqref{eq:psi-loss} is strictly convex in \(\Psi_\ell\), setting its gradient equal to zero yields the unique minimizer
\begin{equation}
    \nabla_{\Psi_\ell} \mathcal{L}_{\Psi_\ell} = 0 \quad \Longleftrightarrow \quad
    \Psi_\ell = \Theta_\ell^\top \Psi_{\ell+1}.
\label{eq:DFP-grad-convergence}
\end{equation}
Minimizing \Eqref{eq:psi-loss} at all layers thus results in a joint stationary state for the feedback matrices coinciding with the linear BP pathway defined in \Eqref{eq:psi_star}:
\begin{equation}
    \Psi_\ell = \Psi^\star_\ell.
\label{eq:psi-equilibrium}
\end{equation}
However, \Eqref{eq:psi_star} defines an arbitrarily long chain of linear mappings, whose singular value spectrum can degenerate with depth, with many values vanishing and a tail growing large \citep{saxe2014exact}. As a consequence, the errors transported to each layer may vanish or explode in magnitude. Normalizing the feedback matrices directly would drive them away from their equilibrium, compromising the linear-exact alignment with the BP pathway. Therefore, since the feedback pathway inherits its conditioning from the forward weights, which evolve following~\Eqref{eq:dfa-update}, we implicitly regularize the former by driving the latter toward orthogonality through the additional local loss
\begin{equation}
    \mathcal{L}_{\perp} = \sum_{\ell=0}^{L-1} \| \Theta_\ell^\top \Theta_\ell - I \|_F^2.
\label{eq:orth-loss}
\end{equation} 
This loss corresponds to a layer-wise squared Frobenius penalty on the deviation from column orthogonality of the forward weights \citep{massart2022orthogonal}. By constraining the singular values of each factor, and therefore those of the entire chain, to remain close to one, this loss implicitly conditions the feedback equilibrium at its source, as also illustrated in Appendix~\ref{app:feedback-orth-norm}. Furthermore, as we will discuss later, this loss is also a requirement for DFP to decrease the bound on its deviation from BP in the nonlinear regime.

Since the forward weights \(\Theta_\ell\) are also updated during training, the feedback system evolves in a non-autonomous setting. To support later analysis of the dynamics, we take the gradient-flow limit of the discrete updates, in which the learning rates act as infinitesimal time constants. We therefore consider the joint dynamics yielding the coupled system:
\begin{equation}
\begin{aligned}
\dot{\Psi}_\ell &= - \eta_\Psi \left(\Psi_\ell  - \Theta_\ell^\top \Psi_{\ell+1} \right) , \\
\dot{\Theta}_\ell &= - \eta_\Theta \left(\phi'(\hat{x}_{\ell+1}) \odot \left(\Psi_{\ell+1}\delta_L\right) x_\ell^\top +  \eta_\perp \nabla_{\Theta_\ell} \mathcal{L}_{\perp} \right),
\end{aligned}
\label{eq:learning-rules}
\end{equation}
where \(\nabla_{\Theta_\ell} \mathcal{L}_{\perp}\) is the orthogonality loss gradient, and \(\eta_\perp\) is an additional scaling factor to modulate its contribution to the update. This coupled system fully specifies DFP, combining the feedback learning rule, the DFA-style forward update, and the orthogonality regularization.

When considering \( \Theta_\ell \) evolving over time, the equilibrium in \Eqref{eq:psi-equilibrium} becomes time-dependent. In this setting, a first condition for convergence is that the system exhibits bounded forward weights and gradients\footnote{Throughout the main text and the appendix, when referring to forward weight updates in the context of direct feedback, we use simply \emph{gradient} as shorthand for the feedback-projected gradient proxy.}, ensuring that the evolution of the forward parameters remains controlled, as arbitrarily large values or updates cannot be tracked by finite feedback matrices. Additionally, a separation of timescales is required, meaning that the feedback matrices have to evolve significantly faster (ideally infinitely faster) than the forward weights, so that the feedback dynamics can track the time-varying equilibrium defined by the moving forward parameters.

\begin{theorem}[Convergence of the feedback dynamics]
Let \(\{\Theta_\ell(t)\}_{\ell=0}^{L-1}\) and \(\{\Psi_\ell(t)\}_{\ell=1}^{L-1}\) denote the forward and feedback weights of a fully-connected network of finite depth \(L\) trained via DFP, or equivalently of a convolutional network under the block-Toeplitz representation \citep{d2019finding}, evolving according to \Eqref{eq:learning-rules}. Assume there exist finite constants \(A_\ell, B_\ell\) such that, uniformly in \(t \geq 0\), 
\begin{equation}
\begin{aligned}
    \|\Theta_\ell(t)\|_2 &\leq A_\ell, & \forall \ell &\in \{0, \dots, L-1\}, \\
    \big\|\tilde{\nabla}_{\Theta_\ell}\mathcal{L}^\top \Psi^\star_{\ell+1}\big\|_2 &\leq B_\ell, & \forall \ell &\in \{1, \dots, L-1\},
\end{aligned}
\end{equation}
where \(\tilde{\nabla}_{\Theta_\ell}\mathcal{L}\) denotes the forward weight update of \Eqref{eq:learning-rules}, and \(\Psi_L = I\).
Then, in the limits of infinite training time \( T \to \infty \) and infinite timescale separation \(\varphi = \eta_\Theta / \eta_\Psi \to 0\), the feedback matrices converge to the chain of transposed forward weights \(\Psi^\star_\ell\) defined in \Eqref{eq:psi_star}:
\begin{equation}
    \lim_{\varphi \to 0}\, \lim_{T \to \infty}\, \big\| \Psi_\ell(T) - \Psi^\star_\ell(T) \big\|_2 = 0, \quad \forall \ell \in \{1, \dots, L-1\},
\end{equation}
and the feedback pathway thus attains exact asymptotic alignment with the BP mapping in the linear regime.
\label{thm:convergence}
\end{theorem}
Appendix~\ref{app:convergence} provides a complete convergence analysis. We first show that the coupled dynamics constitute a singular perturbation problem, to which Tikhonov's theorem applies. We then explicitly derive the tracking error terms and their dynamics, generalizing them to an arbitrary layer $\ell$ and demonstrating that, in the limit of infinitely fast feedback dynamics and infinite time, the error converges to zero regardless of the bounded drift in the forward weights.

Theorem~\ref{thm:convergence} illustrates that, under the given assumptions, DFP's feedback dynamics converge to their moving equilibrium, which in the linear case corresponds to the exact BP gradient mapping. To exactly quantify the divergence introduced by the nonlinearities, we write the BP gradient as $\delta_\ell = \Lambda_\ell J_\ell \delta_L$, where $\Lambda_\ell = \mathrm{diag}(\phi'(\hat{x}_\ell))$ and $J_\ell = \Theta_\ell^\top \prod_{i=\ell+1}^{L-1} \Lambda_i \Theta_i^\top$ carries the output gradient to layer $\ell$. The deviation of the feedback mapping from BP at distance $\ell$ from the output layer is then 
\begin{equation}
    J_{L-\ell} - \Psi_{L-\ell} = \sum_{j=L-\ell+1}^{L-1} \left[\Biggl(\prod_{k=L-\ell}^{j-1} \Theta_k^\top\Biggr) \left(\Lambda_j - I\right) \Biggl(\Theta_j^\top \prod_{i=j+1}^{L-1} \Lambda_i \Theta_i^\top\Biggr)\right] - \mathcal{E}_{L-\ell},
\label{eq:main-text-error}
\end{equation}
where $\mathcal{E}_{L-\ell} = \Psi_{L-\ell} - \Psi^\star_{L-\ell}$ is the tracking error. Assuming activation functions whose derivatives lie in $[0,1]$, the deviation is bounded as
\begin{equation}
    \left\|J_{L-\ell} - \Psi_{L-\ell}\right\|_2 \leq 2\,\gamma^{\ell} + \left\|\mathcal{E}_{L-\ell}\right\|_2,
\label{eq:main-text-bound}
\end{equation}
where $\gamma = \max_{0 \leq k \leq L-1} \|\Theta_k^\top\|_2$ is the maximum singular value among all the forward weights. The bound grows exponentially with the distance from the output layer whenever $\gamma > 1$, and keeping $\gamma$ close to one prevents this depth-dependent amplification, making the orthogonality loss introduced in \Eqref{eq:orth-loss} a required and principled component of DFP's updates. The complete derivation with further discussion and ablations is provided in Appendix~\ref{app:nonlinear_error}.

The pseudocode of DFP is shown in Algorithm~\ref{alg:dfp}. The feedback parameters update stage (1) can be parallelized across all layers and run independently of the subsequent two phases. The forward pass stage (2) is unchanged from the standard formulation, sequentially propagating the input to produce the network's prediction. Lastly, the forward parameters update stage (3) can also be executed in parallel for all layers, enabling simultaneous gradient delivery throughout the network.
\begin{algorithm}[t]
\caption{Direct Feedback Propagation}
\label{alg:dfp}
\begin{algorithmic}[1]
\FOR{each \((x, y) \in \mathcal{D}\)}
    \STATE \textit{\textbf{1) Feedback parameters update}} \hfill \textit{(parallel)}
     \FOR{\(\ell = L-1\) to \(\ell = 1\)}
        \STATE \(\Psi_\ell \gets \Psi_\ell - \eta_\Psi \big(\Psi_\ell - \Theta_\ell^\top \Psi_{\ell+1}\big)\)
    \ENDFOR

    \STATE \textit{\textbf{2) Forward pass}} \hfill \textit{(sequential)}
    \FOR{\(\ell = 1\) to \(\ell = L-1\)}
        \STATE \(x_\ell \gets \phi(\Theta_{\ell-1} x_{\ell-1})\)
    \ENDFOR
    \STATE \(x_L \gets \Theta_{L-1} x_{L-1}\)

    \STATE \textit{\textbf{3) Forward parameters update}} \hfill \textit{(parallel)}
    \STATE \(\delta_L \gets x_L - y\)
    \STATE \(\Theta_{L-1} \gets \Theta_{L-1} - \eta_\Theta \left(\delta_L x_{L-1}^\top + \eta_\perp\nabla_{\Theta_{L-1}}\mathcal{L}_{\perp} \right)\)
     \FOR{\(\ell = L-2\) to \(\ell = 0\)}
        \STATE \(\Theta_\ell \gets \Theta_\ell - \eta_\Theta \left(\phi'(\Theta_{\ell} x_{\ell}) \odot \left(\Psi_{\ell+1}\delta_L\right) x_\ell^\top + \eta_\perp\nabla_{\Theta_\ell}\mathcal{L}_{\perp} \right)\)
    \ENDFOR
\ENDFOR
\end{algorithmic}
\end{algorithm}

\section{Results} 
\label{sec:results} 
In this section, we first analyze DFP's gradient alignment with BP. We then evaluate DFP on classification experiments of increasing complexity, comparing it against the baselines BP and DFA, the current state-of-the-art (GrAPE), the theoretically closest method (DKP), and DRTP, which represents the most lightweight end of the direct feedback spectrum. Lastly, we ablate the orthogonality loss and empirically demonstrate the parallelization advantages of DFP over BP.

\subsection{Gradient alignment}
\begin{figure*}
  \centering  \includegraphics[width=0.99\textwidth]{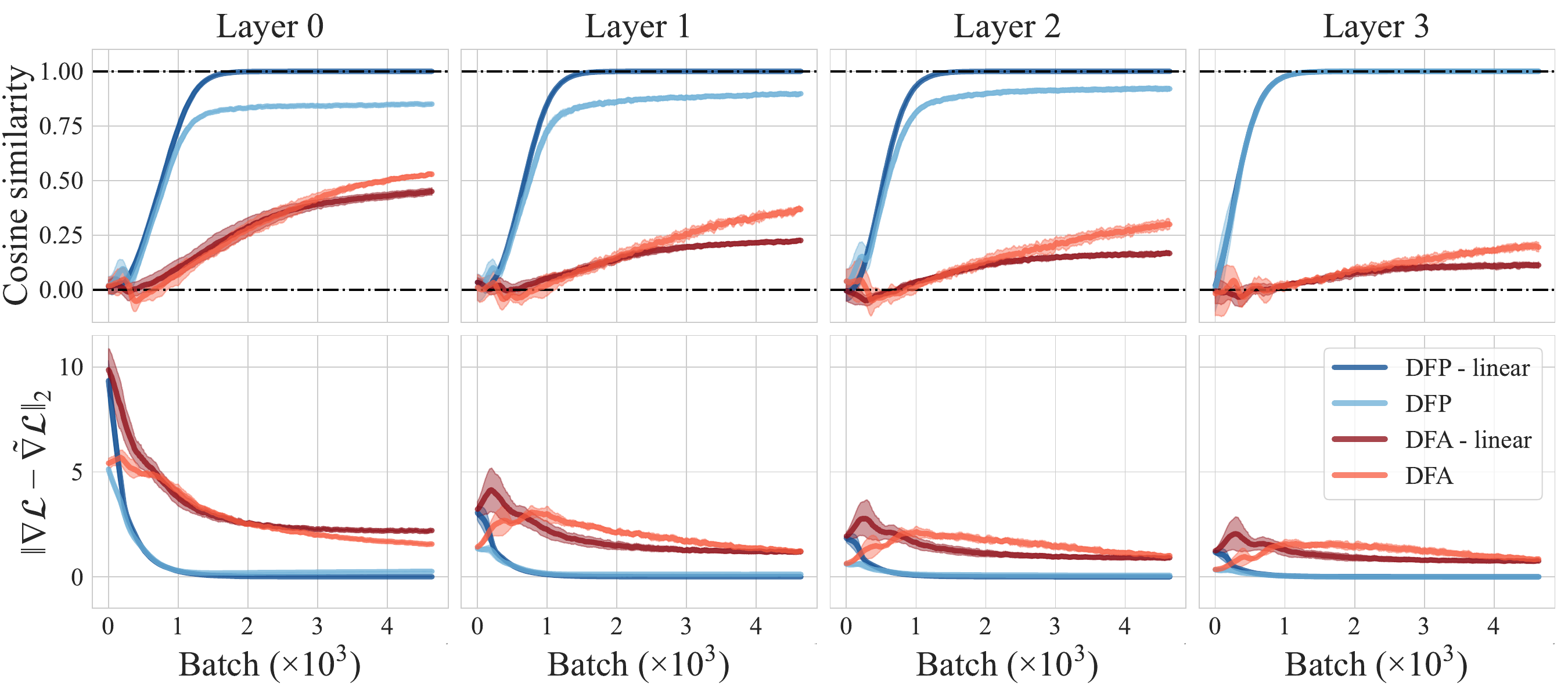}
    \caption{Gradient analysis for DFA (red) and DFP (blue), in linear (dark) and nonlinear (light) settings, averaged over 5 seeds for a 5-layer MLP trained on MNIST. The top row shows the gradient cosine similarity with BP, where DFP reaches perfect alignment in the linear regime and stays consistently above DFA in the nonlinear one. The bottom row shows the batch-averaged L2 norm of the difference between the gradient delivered by each method and the one computed by BP. DFP's gradient difference decreases faster than DFA's in both regimes, approaching zero in every layer.}
\label{fig:alignment}
\end{figure*}

While Theorem~\ref{thm:convergence} assumes constant upper bounds on quantities such as projected gradient magnitudes, the latter typically decay as training proceeds. Therefore, in practice, feedback dynamics that are effectively faster than the forward ones, together with a finite number of update steps, suffice to keep the tracking error small. This is empirically demonstrated in Figure~\ref{fig:alignment}, which illustrates the cosine similarity and magnitude difference between the BP gradients and those of DFP (blue) and DFA (red), in the linear (dark lines) and nonlinear (light lines) regimes, across four hidden layers of a fully-connected network with learning rates \(\eta_\Psi=3\cdot10^{-4}\) and \(\eta_\Theta=1\cdot10^{-5}\). In the linear regime, DFP reaches perfect alignment with BP within a finite number of steps across all layers. When a ReLU activation is introduced, the BP gradient mapping additionally depends on the activation Jacobians, introducing the approximation error in \Eqref{eq:main-text-error}. In this setting, DFP thus only approximates BP gradients, as shown by a cosine similarity below one in Figure~\ref{fig:alignment}. It nevertheless aligns better than DFA, whose alignment must emerge from the forward weights adapting toward the fixed feedback connections \citep{refinetti2021align}. Lastly, DFP's gradient magnitude difference from BP decreases significantly faster and to lower values than DFA's, showing that DFP not only aligns better with the true gradient, but also matches its scale more closely. Figure~\ref{fig:alignment_vgg11} in Appendix~\ref{app:empirical_validation} extends this analysis to a VGG-11 network trained on CIFAR-100, showing that DFP's superior alignment over DFA persists at every layer even in more challenging scenarios.

\subsection{Classification experiments}
To ensure reproducibility of our experiments, the training details, architecture specifications, and best hyperparameters of DFP are extensively reported in Appendix~\ref{app:details}. All implementations are based on the PyTorch framework.

Table~\ref{tab:smaller_results} compares the results of BP, DFA, DRTP, DKP, GrAPE, and DFP for a 4-layer MLP and a VGG-7-like network, averaged across 5 independent seeds. On MNIST and Fashion-MNIST, all methods perform similarly, except DRTP, which falls slightly behind the others with both architectures. On CIFAR-10, DFA, DRTP, and DKP start to show an increased performance gap compared to BP, falling behind by more than $5\%$ absolute accuracy on the MLP. In contrast, DFP and GrAPE show greater resilience, falling behind BP by less than $2\%$ in absolute accuracy. When moving to the VGG-7 network, the gap with BP increases further, with DFA and DRTP underperforming BP by the largest margins, while DKP and GrAPE lag behind by $9$ and $8$ percentage points, respectively. DFP exhibits the strongest resilience, with a gap of only $3.5$ percentage points compared to BP, and outperforms the other direct feedback algorithms in all evaluated scenarios.
\begin{table}[t]
\centering
\caption{Test accuracy in $\%$ (mean $\pm$ standard deviation) averaged over 5 seeds across multiple datasets. The best result among direct feedback algorithms is in bold.}
\resizebox{\linewidth}{!}{
\begin{tabular}{l c cc  cc  cc}
\toprule
\% Accuracy &  & \multicolumn{2}{c}{MNIST} 
  & \multicolumn{2}{c}{Fashion-MNIST} 
  & \multicolumn{2}{c}{CIFAR-10} \\
 Method & Local update & MLP-4 & VGG-7 
& MLP-4 & VGG-7 
& MLP-4 & VGG-7 \\
\midrule
BP   & $\times$ & 98.75$^{\pm0.08}$ & 99.59$^{\pm0.05}$ & 90.71$^{\pm0.11}$ & 93.61$^{\pm0.20}$ & 57.66$^{\pm0.38}$ & 87.17$^{\pm0.25}$ \\
\midrule
DFA  & \checkmark   & 98.31$^{\pm0.08}$ & 99.02$^{\pm0.09}$ & 89.49$^{\pm0.19}$ & 91.43$^{\pm0.20}$ & 46.39$^{\pm1.25}$ & 74.17$^{\pm0.37}$ \\
DRTP  & \checkmark  & 95.67$^{\pm0.03}$ & 98.99$^{\pm0.07}$ & 86.81$^{\pm0.14}$ & 90.34$^{\pm0.16}$ & 37.22$^{\pm0.29}$ & 56.40$^{\pm0.46}$ 
\\
DKP & \checkmark  & 98.27$^{\pm0.14}$ & 99.06$^{\pm0.07}$ & 89.86$^{\pm0.16}$ & 91.94$^{\pm0.27}$ & 51.80$^{\pm1.07}$ & 78.01$^{\pm0.43}$
\\
GrAPE & \checkmark  & 98.28$^{\pm0.05}$ & 99.37$^{\pm0.04}$ & 89.96$^{\pm0.12}$ & 92.68$^{\pm0.19}$ & 55.82$^{\pm0.13}$ & 79.04$^{\pm0.25}$ 
\\
\textbf{DFP} & \checkmark  & \textbf{98.67$^{\boldsymbol{\pm0.08}}$}  & \textbf{99.49$^{\boldsymbol{\pm0.04}}$} & \textbf{90.44$^{\boldsymbol{\pm0.11}}$} & \textbf{93.07$^{\boldsymbol{\pm0.11}}$} & \textbf{56.25$^{\boldsymbol{\pm0.39}}$} & \textbf{83.66$^{\boldsymbol{\pm0.22}}$} \\
\bottomrule
\end{tabular}
}
\label{tab:smaller_results}
\end{table}

In Table~\ref{tab:results_more_complex}, we then compare DFP against DFA, GrAPE, and BP on deeper VGG and residual networks, trained on CIFAR-100 and Tiny ImageNet. The increased complexity severely affects DFA, highlighting its scaling limitation. On the VGG networks, while GrAPE partially recovers this gap, DFP remains the strongest direct feedback method, lagging only $4$ and $7$ percentage points behind BP on CIFAR-100 and reaching similar performance on Tiny ImageNet. On ResNet-20, DFP's approximation of the nonlinear BP chain starts to compound with depth, as the error in \Eqref{eq:main-text-error} accumulates one term per additional layer. Nevertheless, DFP still outperforms DFA and GrAPE by more than $16.5$ and $4.5$ percentage points, respectively, on both datasets, and at a fixed FLOPs budget, its gap over GrAPE widens further, as shown in Figure~\ref{fig:acc_vs_flops} (Appendix~\ref{app:add_results}). On ResNet-56, DFP also outperforms both direct feedback methods, with an improvement over GrAPE on Tiny ImageNet of $1.3$ percentage points, rising to $2.3$ in top-5 accuracy, as shown in Table~\ref{tab:top5_complex} (Appendix~\ref{app:add_results}). Overall, DFP's coupled forward–feedback dynamics deliver a more informative error signal, achieving the highest accuracy among direct feedback methods.
\begin{table}[t]
\centering
\caption{Test accuracy in $\%$ (mean $\pm$ standard deviation) averaged over 5 seeds across multiple datasets. The best result among direct feedback algorithms is in bold.}
\resizebox{\linewidth}{!}{
\begin{tabular}{l cccccccc}
\toprule
\% Accuracy & \multicolumn{4}{c}{CIFAR-100} & \multicolumn{4}{c}{Tiny ImageNet} \\
Method & VGG-9 & VGG-11 & ResNet-20 & ResNet-56 & VGG-9 & VGG-11 & ResNet-20 & ResNet-56 \\
\midrule
BP    & 64.62$^{\pm0.14}$ & 66.93$^{\pm0.17}$ & 68.04$^{\pm0.12}$ & 72.32$^{\pm0.58}$ & 47.88$^{\pm0.25}$ & 49.26$^{\pm0.73}$ & 52.94$^{\pm0.31}$ & 56.83$^{\pm0.25}$ \\
\midrule
DFA   & 41.41$^{\pm0.88}$ & 38.78$^{\pm0.75}$ & 18.48$^{\pm0.69}$ & 14.50$^{\pm0.80}$ & 27.51$^{\pm0.42}$ & 26.05$^{\pm0.13}$ & 11.41$^{\pm0.55}$ & 9.20$^{\pm0.49}$ \\
GrAPE & 49.36$^{\pm0.22}$ & 47.87$^{\pm0.30}$ & 35.85$^{\pm0.57}$ & 36.87$^{\pm0.77}$ & 37.65$^{\pm0.31}$ & 35.23$^{\pm0.44}$ & 22.54$^{\pm1.11}$ & 22.35$^{\pm0.44}$ \\
\textbf{DFP} & \textbf{60.92}$^{\boldsymbol{\pm0.28}}$ & \textbf{59.63}$^{\boldsymbol{\pm0.63}}$ & \textbf{40.78}$^{\boldsymbol{\pm0.71}}$ & \textbf{38.41}$^{\boldsymbol{\pm1.07}}$ & \textbf{47.50}$^{\boldsymbol{\pm0.25}}$ & \textbf{48.71}$^{\boldsymbol{\pm0.31}}$ & \textbf{27.92}$^{\boldsymbol{\pm0.94}}$ & \textbf{23.69}$^{\boldsymbol{\pm2.02}}$ \\
\bottomrule
\end{tabular}}
\label{tab:results_more_complex}
\end{table}

\subsection{Orthogonality loss ablation}
The orthogonality loss is a principled component enhancing DFP's performance, yet it constitutes DFP's primary computational bottleneck due to its cubic complexity. We therefore show in Table~\ref{tab:orth_freq} that increasing the interval at which it is applied mitigates its cost without degrading performance. These results concern a VGG-9 network trained on CIFAR-100, under the same training setting as in Table~\ref{tab:results_more_complex}. They show that the update interval can be extended even to one update every $50$ batches when compensated by an increased $\eta_\perp$, without affecting performance. As predicted by \Eqref{eq:main-text-bound}, when no orthogonality loss is applied ($\infty$ interval), the spectral norms of the forward weights are left uncontrolled, and the gradient error bound grows much faster with depth. Here, DFP achieves only $49.22\%$ test accuracy, which is nevertheless on par with GrAPE in the same setting, even though the latter still applies normalization to its feedback matrices. If GrAPE's normalization is turned off as well, keeping the remaining hyperparameters unchanged, its accuracy drops to $46.52\%$ (or to $47.73\%$ after a dedicated hyperparameter search). Extending this ablation, Table~\ref{tab:init_orth_ablation} in Appendix~\ref{app:empirical_validation} shows that applying DFP's exact initialization and orthogonality loss to DFA and GrAPE does not transfer the same benefits, and can even deteriorate their accuracy. This attributes DFP's gains to the principled interplay between the orthogonal regularization and its feedback dynamics. Figure~\ref{fig:init_ablations} confirms this from the opposite direction, showing DFP's robustness as it recovers its full performance even from perturbed or randomly initialized feedback matrices, but not when the feedback dynamics are frozen. Lastly, Figure~\ref{fig:feedback_diag} in Appendix~\ref{app:feedback-orth-norm} illustrates how the orthogonality loss conditions the singular-value spectrum of the feedback pathway in practice, also leading to projected gradients with more balanced magnitudes across layers.
\begin{table}[t]
\centering
\caption{Top-1 test accuracy ($\%$) and training time per epoch (seconds) for a VGG-9 network trained on CIFAR-100, at varying update intervals for $\mathcal{L}_\perp$ (mean $\pm$ standard deviation over 10 runs).}
\resizebox{\linewidth}{!}{
\begin{tabular}{l cccccc|c}
\toprule
$\mathcal{L}_\perp$ update interval & 1 & 3 & 5 & 10 & 20 & 50 & $\infty$ \\
\midrule
$\eta_\perp$ & 0.08 & 0.32 & 0.97 & 1.35 & 2.52 & 2.91 & 0 \\
Top-1 accuracy & 60.67$^{\pm0.31}$ & 60.60$^{\pm0.25}$ & 60.84$^{\pm0.23}$ & 60.93$^{\pm0.43}$ & 60.85$^{\pm0.43}$ & 60.45$^{\pm0.27}$ & 49.22$^{\pm0.37}$ \\
Time per epoch & 10.91$^{\pm0.04}$ & 8.08$^{\pm0.01}$ & 7.77$^{\pm0.01}$ & 7.50$^{\pm0.01}$ & 7.31$^{\pm0.02}$ & 7.30$^{\pm0.06}$ & 7.10$^{\pm0.01}$ \\
\bottomrule
\end{tabular}
}
\label{tab:orth_freq}
\end{table}

\subsection{Parallelization experiments}
To demonstrate that parallelizability leads to concrete wall-clock gains, we measure the training speedup over BP of a parallel DFP implementation for an MLP trained on MNIST at varying width, depth, and orthogonality-update intervals. DFP exploits its update locality through pipelined model parallelism, while BP is data-parallelized. We evaluate each method on its fastest deployment between one and four H100 GPUs. The implementation details are described in Appendix~\ref{app:parall}.
\begin{figure*}
  \centering
\includegraphics[width=0.99\textwidth]{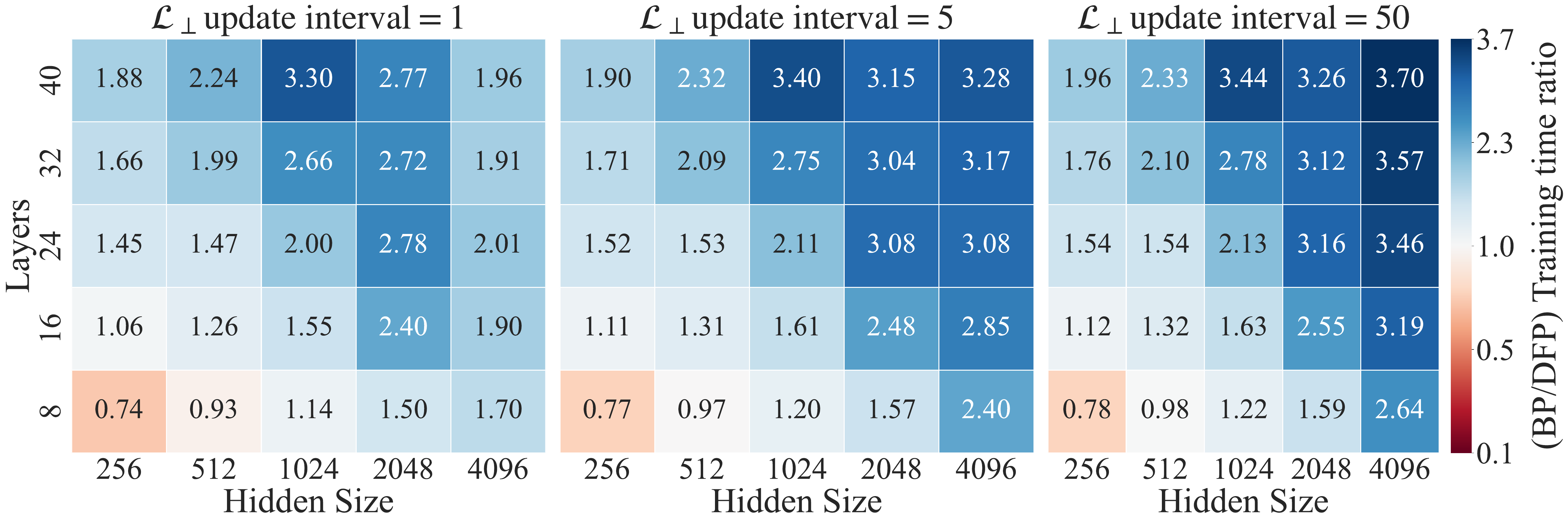}
\caption {Training time ratio of data-parallel BP to model-parallel DFP (values above $1$ indicate that DFP is faster) for an MLP trained on MNIST, with each method using its best result on one or four H100 GPUs, averaged over $5$ epochs. Each matrix corresponds to a different $\mathcal{L}_\perp$ update interval, spanning once every $1$, $5$, and $50$ batches. DFP trains faster than BP in almost all evaluated settings, with gains growing with depth and width, reaching up to a $3.7\times$ speedup.}
\label{fig:ratio}
\end{figure*}

Figure~\ref{fig:ratio} shows that, in this setting, DFP trains faster than BP in almost all evaluated scenarios. Only for the smallest networks is DFP slower, as, at that scale, the step time is dominated by the fixed overheads of its pipelined forward pass and inter-GPU synchronization. As depth or width increases, BP begins to lag behind DFP, which is not constrained by a sequential backward pass and requires far less data movement. For wider networks, the cubic cost of the orthogonality loss deteriorates DFP's speedup when it is applied at every batch. Applying it once every $5$ batches already flattens this trend, and larger intervals reverse it entirely, with DFP reaching up to a $3.7\times$ speedup over BP at the largest depths and widths. In this setting, DFP also results in lower peak memory and data movement, as detailed in Appendix~\ref{app:add_results}, together with a comparison with model-parallel BP.

\section{Discussion and Future Work}
\label{sec:discussion}
While DFP significantly improves upon previous direct feedback methods, its feedback-weight update relies on the transpose of the forward weights. In contrast to BP, it does not strictly reintroduce weight transport from the error-propagation perspective, as the forward weights are never involved in propagating the error signal \citep{nokland2016direct, akrout2019deep, ororbia2023brain}. It does, however, require access to the transposed forward weights in an absolute sense, constituting one of DFP's trade-offs for a closer alignment with BP. For this reason, DFP's locality should be read as layer-level computational locality, with updates involving only quantities at the layer itself and the adjacent layers, rather than locality at the level of individual biological synapses. From the biological-plausibility perspective that also motivated DFA, such an implementation would additionally require learning a symmetric set of weights, a mechanism already explored in the literature \citep{kolen1994backpropagation, akrout2019deep}, which we leave as a future extension. For hardware implementations, this requirement is directly supported by transposable memory structures, enabling bidirectional access to the stored weights \citep{kim2018efficient, song202328, yuan202514}.

A possible avenue for future work is to incorporate nonlinearities in the feedback-weight update of DFP, potentially yielding gradients even more aligned with those of BP in the nonlinear regime. However, such a formulation might lose DFP’s independence between the feedback-weight update and the forward pass. This will also require solving a stability challenge. Indeed, preliminary experiments show that the activities change substantially from batch to batch, and this fast-changing component conflicts with the large learning rate that the feedback weights require to track the slowly varying forward weights. 

Finally, while our parallel implementation validates the wall-clock time gains already achievable with a standard PyTorch implementation, substantially larger gains beyond MLP workloads will require custom CUDA kernels. This also motivates exploring implementations on custom massively parallel hardware, such as Intel Loihi \citep{davies2018loihi}, the Graphcore IPU \citep{jia2019dissecting}, or photonic processors, the latter already explored for DFA by \citet{filipovich2022silicon}.

\section{Conclusion}
\label{sec:conclusion}
In this work, we presented DFP, a novel direct feedback algorithm that addresses credit assignment in deep neural networks from a perspective complementary to that of DFA. While the latter enables learning by implicitly aligning the forward weights with fixed random direct connections, DFP instead introduces dynamics on the feedback weights to drive their alignment toward the forward weights, explicitly coupling the two. We demonstrated analytically that, under fast feedback and slow forward dynamics, DFP's feedback matrices are guaranteed to eventually deliver gradients matching those of BP in the linear regime, with an exactly characterized and explicitly bounded deviation in the nonlinear regime. Our experiments empirically confirmed this result, exhibiting exact gradient alignment with BP in linear networks and higher alignment than DFA in nonlinear ones. This is reflected in classification performance, where DFP outperforms previous direct feedback variants, narrowing the gap with BP while preserving the update locality of both forward and feedback weights, and thus its parallelizability. Exploiting this property, DFP empirically achieved a speedup over BP in almost all evaluated MLP depths and widths. DFP therefore provides a mathematically grounded algorithm that extends DFA and further narrows the remaining gap between direct feedback learning methods and BP.

\subsection*{Acknowledgments}
This publication is part of the project SynergAI (file number NGF.1607.22.010) of the AiNed Fellowship research programme, financed by the Dutch Research Council (NWO) and the Microelectronics Department of TU Delft. This work used the Dutch national e-infrastructure with the support of the SURF Cooperative using grant no. EINF-12312, and the DelftBlue supercomputer. We thank Douwe den Blanken for constructive discussions on the implementation. Justin Dauwels and Charlotte Frenkel contributed equally to this work.

\subsection*{AI use statement}
In this work, we used generative AI tools to aid and polish the text (main manuscript and appendices), to assist in writing the code, especially for plot generation or the parallel implementation on multiple devices starting from the authors' codebase, and to double-check the correctness of both the code and the mathematical claims and proofs, which were formulated and written by the authors. We have not used generative AI tools to generate synthetic datasets, develop theoretical models or conceptual frameworks, formulate mathematical claims, or propose or refine hypotheses, and the remaining tasks with required disclosure are not applicable to this work. We have reviewed all AI-assisted work. LLM-generated code and text were verified for correctness by the first author. We take responsibility for the final content of this work, including text, claims, and artifacts produced with the aid of generative AI.

\bibliography{iclr2027_conference}
\bibliographystyle{iclr2027_conference}

\appendix

\section{Appendix}

\subsection{Convergence under separation of timescales}
\label{app:convergence}
In this section, we analyze why a separation of timescales constitutes a sufficient condition, under the mentioned assumptions, for the feedback matrices to converge to the chain of transposed forward weights that defines the linear BP gradient mapping. In contrast to DFA, where the forward weights align with the feedback matrices to enable learning, DFP addresses the problem from the opposite perspective, forcing the feedback matrices to track the forward weights. As will be demonstrated in this proof, a sufficient condition for achieving this objective is the presence of a separation of timescales, whereby the dynamics of the feedback matrices evolve on a much faster timescale than those of the forward weights. Intuitively, if the forward weights evolve too rapidly, the feedback matrices cannot track their changes. Consequently, the feedback matrices must evolve on an (ideally infinitely) faster timescale than the forward weights. This setting is known in the literature as a singular perturbation problem, and Tikhonov's theorem provides a proof of convergence of such systems. For completeness, we first show how our problem is a singular perturbation system to use Tikhonov's theorem, and then we also provide a complete proof of convergence, showing the generic formulation for the time evolution at a generic layer $\ell$. Importantly, throughout the whole section, for the sake of notational brevity, we do not explicitly denote the time dependence of variables unless strictly necessary. Nevertheless, we highlight that all quantities, including forward weights, feedback weights, gradients, and tracking errors, are time-varying (for instance, $\Psi_\ell(t)$ will be written simply as $\Psi_\ell$).

\paragraph{Singular perturbation formulation.} We begin by introducing the general formulation. Let us consider a system in singular perturbation form:
\begin{equation}
\begin{aligned}
\dot{x} &= f(x, z) \qquad \\ 
\varphi \dot{z} &= g(x, z),
\end{aligned}
\label{eq:singular-form}
\end{equation}
where \( 0 < \varphi \ll 1 \) multiplies the time derivative of \(z\), inducing a separation of timescales between the slow variable \(x\) and the fast variable \(z\). In the limit \(\varphi \to 0\), the second equation degenerates into \(g(x, z) = 0\). Denoting its root by \(z = \psi(x)\), the degenerate system is defined as
\begin{equation}
\begin{aligned}
\dot{x} &= f(x, \psi(x)) \qquad \\ 
z &= \psi(x),
\end{aligned}
\label{eq:degenerated}
\end{equation}
where the slow variable \(x\) then evolves according to the root of \(g(x, z)\). The fast variable \(z\), in turn, is governed by the associated system \(\dot{z} = g(x, z)\) obtained by treating the slow \(x\) as a constant. Tikhonov's theorem states that, as \(\varphi \to 0\), the solution of the full system in \Eqref{eq:singular-form} converges to that of the degenerate system, provided \(z = \psi(x)\) is an asymptotically stable equilibrium of the associated system~\citep{tikhonov1952systems, o1991singular, verhulst2005methods}.

We now show that the coupled DFP dynamics of \Eqref{eq:learning-rules} instantiate exactly this structure, with the feedback matrices as the fast variable converging to the chain of transposed forward weights, and the forward weights as the slow variable evolving, in the limit, under exact (linear) BP gradients. Recalling the learning rules
\begin{equation}
\begin{aligned}
\frac{d\Psi_\ell}{dt} &= - \eta_\Psi \left(\Psi_\ell - \Theta_\ell^\top \Psi_{\ell+1} \right), \\
\frac{d\Theta_\ell}{dt} &= - \eta_\Theta \left(\phi'(\hat{x}_{\ell+1}) \odot \left(\Psi_{\ell+1}\delta_L\right) x_\ell^\top + \eta_\perp \nabla_{\Theta_\ell}\mathcal{L}_{\perp} \right),
\end{aligned}
\label{eq:tikhonov-form}
\end{equation}
to exhibit the singular perturbation structure explicitly, we define the timescale ratio as
\begin{equation}
\varphi = \frac{\eta_\Theta}{\eta_\Psi},
\label{eq:varphi_def}
\end{equation}
and measure time in units \(s\) of the slow forward timescale, such that \( \frac{ds}{dt} = \eta_\Theta\).
By applying the chain rule and substituting \Eqref{eq:varphi_def} into \Eqref{eq:tikhonov-form}, we obtain:
\begin{equation}
\begin{aligned}
\varphi\,\frac{d\Psi_\ell}{ds}
&=
-\left(\Psi_\ell-\Theta_\ell^\top\Psi_{\ell+1}\right), \\
\frac{d\Theta_\ell}{ds}
&=
-\left(\phi'(\hat{x}_{\ell+1})\odot\left(\Psi_{\ell+1}\delta_L\right) x_\ell^\top + \eta_\perp\nabla_{\Theta_\ell}\mathcal{L}_{\perp} \right),
\end{aligned}
\label{eq:tikhonov-form-rescaled}
\end{equation}
which is exactly the canonical form of \Eqref{eq:singular-form}, with the small parameter \(\varphi=\eta_\Theta/\eta_\Psi\) multiplying the derivative of the fast variable \(\Psi\). Since the feedback loss \(\mathcal{L}_{\Psi_\ell}\) of \Eqref{eq:psi-loss} is strictly convex in \(\Psi_\ell\), its unique minimum \(\Psi_\ell = \Theta_\ell^\top \Psi_{\ell+1}\) is an asymptotically stable equilibrium of the associated system, satisfying Tikhonov's stability condition. Therefore, according to Tikhonov's theorem, in the limit \(\varphi\to0\), the feedback dynamics collapse to the root of the associated system
\begin{equation}
\Psi_\ell = \Theta_\ell^\top \Psi_{\ell+1},
\end{equation}
which recursively yields
\begin{equation}
\Psi_\ell = \prod_{i=\ell}^{L-1}\Theta_i^\top = \Psi_\ell^\star.
\end{equation}

Tikhonov's theorem therefore guarantees that the feedback matrices remain within \(O(\varphi)\) of their moving equilibrium over any finite training interval. Theorem~\ref{thm:convergence}, however, concerns the infinite-horizon limit \(T\to\infty\). Extending Tikhonov's guarantee to the infinite interval requires the additional assumption of uniform asymptotic stability of the slow system~\citep{hoppensteadt1966singular}, that is, of the forward weights. Such a property cannot be guaranteed in general, as the gradient descent is on an objective that is non-convex in the individual weight matrices, even in the linear regime, and acts through the matrices \(\Psi^\star_\ell\) corresponding to a chain of transposed forward weights. Nevertheless, the orthogonality regularizer of \Eqref{eq:orth-loss} constrains each factor toward the orthogonal manifold, keeping the singular values of the chain close to \(1\) and the dynamics well-conditioned, free of vanishing or exploding values, making this stability assumption reasonable in our setting (note that the orthogonality-loss gradients act only on the slow forward weights and do not alter the feedback update rule). We nevertheless prove the infinite-horizon result directly, without invoking the infinite-interval extension, by deriving a uniform tracking bound whose lag term remains bounded independently of \(T\). Taking the successive limits \(T\to\infty\) and \(\varphi\to 0\) then drives the tracking error to zero, yielding exact alignment with the (linear) BP mapping.

\paragraph{Extensive proof.} To formalize this argument, we first derive the convergence proof for the last three layers, and we then introduce a generic formulation demonstrating that it converges for every layer in the network. 

As we have seen in Section~\ref{sec:method}, DFP's fixed point for the feedback matrices corresponds to \Eqref{eq:DFP-grad-convergence}. Therefore, we can define the instantaneous tracking error between our current $\Psi_\ell$ and the instantaneous desired value $\Psi^{\star}_\ell$ as
\begin{equation}
\mathcal{E}_{\ell} = \Psi_\ell - \Psi^{\star}_\ell,
\label{eq:conv-proof-error-def}
\end{equation}
to analyze its dynamics throughout training. We can proceed by analyzing the tracking error dynamics, given by:
\begin{equation}
\begin{aligned}
\dot{\mathcal{E}}_{\ell} &= \dot{\Psi}_\ell - \dot{\Psi}^{\star}_\ell \\
&= -\eta_{\Psi}\left(\Psi_\ell - \Theta_\ell^\top \Psi_{\ell+1} \right)- \dot{\Psi}^{\star}_\ell,
\end{aligned}
\label{eq:conv-proof-error-time-evolution}
\end{equation}
where we have substituted the gradient defined in \Eqref{eq:psi-loss-expected-grad}. Now, we add and subtract the same quantity $\Theta_\ell^\top \Psi^{\star}_{\ell+1}$, and use the recursive formulation of the feedback matrices in \Eqref{eq:psi_star}, obtaining
\begin{equation}
\begin{aligned}
    \dot{\mathcal{E}}_{\ell} &= -\eta_{\Psi}\left(\Psi_\ell  - \Theta_\ell^\top \Psi^{\star}_{\ell+1} + \Theta_\ell^\top \Psi^{\star}_{\ell+1} - \Theta_\ell^\top \Psi_{\ell+1} \right)- \dot{\Psi}^{\star}_\ell \\
    &= -\eta_{\Psi}\left(\Psi_\ell  - \Psi^{\star}_{\ell} + \Theta_\ell^\top \Psi^{\star}_{\ell+1} - \Theta_\ell^\top \Psi_{\ell+1} \right)- \dot{\Psi}^{\star}_\ell \\
    &= -\eta_{\Psi}\left(\Psi_\ell  - \Psi^{\star}_{\ell} - \Theta_\ell^\top \left(\Psi_{\ell+1} - \Psi^{\star}_{\ell+1}\right) \right)- \dot{\Psi}^{\star}_\ell.
\end{aligned}
\label{eq:conv-proof-error-psi-grouping}
\end{equation}
By applying the definition of the tracking error in  \Eqref{eq:conv-proof-error-def} to \Eqref{eq:conv-proof-error-psi-grouping}, we obtain:
\begin{equation}
    \dot{\mathcal{E}}_{\ell} = -\eta_{\Psi} \mathcal{E}_{\ell} +  \eta_{\Psi}\Theta_\ell^\top \mathcal{E}_{\ell+1}- \dot{\Psi}^{\star}_\ell.
\label{eq:conv-proof-error-pre-int-factors}
\end{equation}
We can now define an auxiliary function $f_\ell(t)$ as
\begin{equation}
f_\ell(t) = \eta_{\Psi}\Theta_\ell^\top \mathcal{E}_{\ell+1} - \dot{\Psi}^{\star}_{\ell},
\label{eq:ft}
\end{equation}
allowing us to rewrite \Eqref{eq:conv-proof-error-pre-int-factors} in a more compact way:
\begin{equation}
    \dot{\mathcal{E}}_{\ell} + \eta_{\Psi} \mathcal{E}_{\ell} = f_\ell(t).
\label{eq:int-factor-error}
\end{equation}
Noticing that \Eqref{eq:int-factor-error} takes the form ${\dot{y}}(t) + {p(t)}{y}(t) = f(t)$, we can proceed by using the integrating factor method, and for clarity, in this part of the proof we explicitly denote time dependence where required. For readers unfamiliar with this method, we define the integrating factor $r(t)$ as:
\begin{equation}
    r(t) = e^{\int {p(t)}\,dt}.
\end{equation}
Multiplying both sides by $r(t)$ results in
\begin{equation}
    r(t)\dot{y}(t) + r(t){p(t)}y(t) = r(t)f(t),
\end{equation}
and by applying the derivative product rule, the left-hand side is rewritten as:
\begin{equation}
    \frac{d}{dt} \left( r(t)y(t) \right) = r(t)f(t).
\end{equation}
In our specific case, by multiplying both sides by the integrating factor $r(t) = e^{\eta_{\Psi} t}$, we obtain:
\begin{equation}
    e^{\eta_{\Psi}t} \dot{\mathcal{E}}_{\ell} + e^{\eta_{\Psi}t} \eta_{\Psi} \mathcal{E}_{\ell} = e^{\eta_{\Psi}t} f_\ell(t),
\end{equation}
which can now be written as
\begin{equation}
    \frac{d }{dt} \left( e^{\eta_{\Psi}t} \mathcal{E}_{\ell} \right) = e^{\eta_{\Psi}t} f_\ell(t).
\end{equation}
Continuing by integrating both sides we obtain:
\begin{equation}
    \int_0^T \frac{d }{dt} \left( e^{\eta_{\Psi}t} \mathcal{E}_{\ell} \right) dt = \int_0^T e^{\eta_{\Psi}t} f_\ell(t) dt,
\end{equation}
where the left-hand side is equal to the difference of $e^{\eta_{\Psi}t}\mathcal{E}_{\ell}$ evaluated at $t=T$ and $t=0$:
\begin{equation}
    e^{\eta_{\Psi} T} \mathcal{E}_{\ell} (T) - \mathcal{E}_{\ell} (0)  = \int_0^T e^{\eta_{\Psi}t} f_\ell(t) dt.
\end{equation}
By moving $\mathcal{E}_\ell(0)$ to the right-hand side of the equation, and by multiplying everything by $ e^{-\eta_{\Psi} T}$, we obtain:
\begin{equation}
\mathcal{E}_{\ell} (T) =  e^{-\eta_{\Psi} T} \mathcal{E}_{\ell} (0) + \int_0^T e^{\eta_{\Psi} \left(t-T\right)} f_\ell(t) dt.
\end{equation}
Finally, by substituting back $f_\ell(t)$ from \Eqref{eq:ft}, we obtain the final form of our tracking error after a specific training time $T$:
\begin{equation}
\begin{aligned}
\mathcal{E}_{\ell} (T)
&=  e^{-\eta_{\Psi} T} \mathcal{E}_{\ell} (0)
+ \int_0^T e^{\eta_{\Psi} (t-T)}
\left(
\eta_{\Psi}\Theta_\ell^\top \mathcal{E}_{\ell+1}
- \dot{\Psi}^{\star}_{\ell}
\right) dt
\\
&=  e^{-\eta_{\Psi} T} \mathcal{E}_{\ell} (0)
+ \eta_{\Psi}\int_0^T e^{\eta_{\Psi} (t-T)} \Theta_\ell^\top \mathcal{E}_{\ell+1} dt - \int_0^T e^{\eta_{\Psi} (t-T)} \dot{\Psi}^\star_{\ell} dt.
\end{aligned}
\label{eq:conv-proof-error-general-form}
\end{equation}
Now, we can define three auxiliary variables for brevity in the following derivations: 
\begin{equation}
\begin{aligned}
S_\ell &= e^{-\eta_{\Psi} T} \, \mathcal{E}_{\ell} (0) \\
P_\ell &= \eta_{\Psi} \int_0^T e^{\eta_{\Psi} (t-T)} \, \Theta_{\ell}^\top \mathcal{E}_{\ell+1} \, dt \\
Q_\ell &= \int_0^T e^{\eta_{\Psi} (t-T)} \, \dot{\Psi}^\star_{\ell} \, dt.
\end{aligned}
\label{eq:spqr}
\end{equation}
Here, we observe that the tracking error of the feedback matrices for a generic layer $\ell$ can be decomposed into three components. The first two, $S_\ell$ and $P_\ell$, represent the ``memory'' terms: $S_\ell$ incorporates the error contribution from the current layer, while $P_\ell$ integrates the effect from higher layers. The remaining component, $Q_\ell$, integrates the forward weights lag term.

\paragraph{Tracking Error Convergence at $\ell = L-1$.}Starting from the last layer $\ell = L-1$, we now evaluate the tracking error in the limit $T \to \infty$, as we are interested in the convergence of DFP's feedback matrices. To do so, we first define the boundary condition $\mathcal{E}_{L} = 0$, as we have no tracking error coming from the next layer at $\ell =L-1$, thus reducing the first integral to 0. Furthermore, as mentioned in Section~\ref{sec:method}, as a boundary condition we also have $\Psi_{L} = I$, and thus $\dot{\Psi}_{L} = 0$. As a consequence of these boundary conditions, we have that $P_{L-1}=0$, resulting in:
\begin{equation}
\begin{aligned}
\mathcal{E}_{L-1} (T) &= S_{L-1} - Q_{L-1}\\
&= e^{-\eta_{\Psi} T} \mathcal{E}_{L-1} (0) -  \int_0^T e^{\eta_{\Psi} \left(t-T\right)} \dot{\Theta}_{L-1}^\top dt.
\end{aligned}
\end{equation}
Before evaluating the limit, we expand the time derivative of \( \Theta_{L-1} \), which evolves according to the continuous-time update in \Eqref{eq:learning-rules}. We denote the DFP gradient proxy by $\tilde{\nabla}_{\Theta_\ell} \mathcal{L}$. Note that, for \( \ell = L-1 \), the projected error coincides with the true gradient since \( \Psi_L = I\), and thus \( \tilde{\nabla}_{\Theta_{L-1}} \mathcal{L} = \nabla_{\Theta_{L-1}} \mathcal{L} \). By assuming that the gradient's norm can be bounded by an arbitrarily large finite quantity, that is, $\exists B_{L-1} : \|\tilde{\nabla}_{\Theta_{L-1}} \mathcal{L}\|_2 \leq B_{L-1} ,\, \forall t \geq 0$, which also absorbs the orthogonality gradient when present, we can therefore write
\begin{equation}
\begin{aligned}
\mathcal{E}_{L-1}(T) &= e^{-\eta_{\Psi} T} \mathcal{E}_{L-1} (0) + \eta_{\Theta} \int_0^T e^{\eta_{\Psi} \left(t-T\right)} \tilde{\nabla}_{\Theta_{L-1}} \mathcal{L}^\top dt \\
\| \mathcal{E}_{L-1}(T) \|_2 &= \left\| e^{-\eta_{\Psi} T} \mathcal{E}_{L-1} (0) + \eta_{\Theta} \int_0^T e^{\eta_{\Psi} \left(t-T\right)} \tilde{\nabla}_{\Theta_{L-1}} \mathcal{L}^\top dt \right\|_2 \\
&\leq e^{-\eta_{\Psi} T} \|\mathcal{E}_{L-1}(0)\|_2 + \eta_{\Theta} B_{L-1}\int_0^T e^{\eta_{\Psi} \left(t-T\right)} dt \\
&\leq e^{-\eta_{\Psi} T} \|\mathcal{E}_{L-1}(0)\|_2 + \frac{\eta_{\Theta}}{\eta_{\Psi}} B_{L-1} \left(1 - e^{-\eta_{\Psi}T} \right),
\end{aligned}
\label{eq:error-L-1-norm-bound}
\end{equation}
where we have applied the triangle inequality and the integral triangle inequality. Computing the limit on both sides, we obtain
\begin{equation}
\begin{aligned}
    \lim_{T \to \infty} \| \mathcal{E}_{L-1}(T) \|_2 &\leq \lim_{T \to \infty} \left( e^{-\eta_{\Psi} T} \|\mathcal{E}_{L-1}(0)\|_2 + \frac{\eta_{\Theta}}{\eta_{\Psi}} B_{L-1} \left(1 - e^{-\eta_{\Psi}T} \right)\right)\\
    &\leq \|\mathcal{E}_{L-1}(0)\|_2 \lim_{T \to \infty} e^{-\eta_{\Psi} T}  + \frac{\eta_{\Theta}}{\eta_{\Psi}} B_{L-1} \lim_{T \to \infty}\left(1 - e^{-\eta_{\Psi}T} \right),
\end{aligned}
\end{equation}
and in the limit $T \to \infty$, the term $e^{-\eta_{\Psi} T}$ vanishes, yielding the following asymptotic bound on the tracking error's norm:
\begin{equation}
    \lim_{T \to \infty} \| \mathcal{E}_{L-1}(T) \|_2 \leq \frac{\eta_{\Theta}}{\eta_{\Psi}} B_{L-1}.
\end{equation}
Therefore, the tracking error can be made arbitrarily small by ensuring a sufficiently large timescale separation between the forward and feedback dynamics, and, given the definition of the timescale ratio in~\Eqref{eq:varphi_def}, it vanishes in the limit:
\begin{equation}
\lim_{\varphi \to 0} \lim_{T \to \infty} \| \mathcal{E}_{L-1}(T) \|_2 \leq \lim_{\varphi \to 0} \varphi B_{L-1} =0 .
\end{equation}
\paragraph{Tracking Error Convergence at $\ell = L-2$.} When considering the layer $L-2$, we have to take into account all terms in \Eqref{eq:conv-proof-error-general-form}, having:
\begin{equation}
\begin{aligned}
\mathcal{E}_{L-2} (T) &= S_{L-2}+P_{L-2}-Q_{L-2}\\
&= e^{-\eta_{\Psi} T} \mathcal{E}_{L-2} (0)
+ \eta_{\Psi}\int_0^T e^{\eta_{\Psi} (t-T)} \Theta_{L-2}^\top \mathcal{E}_{L-1} dt - \int_0^T e^{\eta_{\Psi} (t-T)} \dot{\Psi}^\star_{L-2} dt .
\end{aligned}
\end{equation}
Similarly to what we did for $\mathcal{E}_{L-1}$, we can demonstrate that in the limit $T \to \infty$, if $\varphi \to 0$, then $\mathcal{E}_{L-2} \to 0$. By applying the triangle inequality, it is sufficient to demonstrate that
\begin{equation}
\lim_{\varphi \to 0} \lim_{T \to \infty} \| \mathcal{E}_{L-2}(T) \|_2 
\leq 
\lim_{\varphi \to 0} \lim_{T \to \infty} \Big( \|S_{L-2}\|_2 + \|P_{L-2}\|_2 + \|Q_{L-2}\|_2 \Big)
= 0.
\label{eq:spqr-lims-linear}
\end{equation}
Starting with $S_{L-2}$, we have
\begin{equation}
    \| S_{L-2} \|_2 = e^{-\eta_{\Psi} T}\|\mathcal{E}_{L-2} (0) \|_2.
\label{eq:s-bound-L-2}
\end{equation}
Taking the limit as $T \to \infty$ gives
\begin{equation}
    \lim_{T \to \infty} \| S_{L-2} \|_2  = \lim_{T \to \infty} e^{-\eta_{\Psi} T}\|\mathcal{E}_{L-2} (0) \|_2 = 0, 
\label{eq:s-lim}
\end{equation}
and therefore the same applies in the limit $\varphi \to 0$. Proceeding with $P_{L-2}$, we have
\begin{equation}
\begin{aligned}
\|P_{L-2}\|_2 &=\eta_{\Psi} \left\| \int_0^T e^{\eta_{\Psi} (t-T)} \, \Theta_{L-2}^\top \mathcal{E}_{L-1} dt \right\|_2\\
&\leq \eta_{\Psi} \int_0^T e^{\eta_{\Psi} (t-T)} \, \left\|\Theta_{L-2}^\top\right\|_2 \left\|\mathcal{E}_{L-1}\right\|_2 dt.
\end{aligned}
\label{eq:p-norm-bound}
\end{equation}
As the weights of a neural network are typically penalized by a weight decay (and in our case through an orthogonality loss), it is reasonable to assume that $\exists A_{L-2} : \| \Theta_{L-2}^\top\|_2 \leq A_{L-2} ,\, \forall t \geq 0$. Furthermore, from \Eqref{eq:error-L-1-norm-bound}, we have that
\begin{equation}
\begin{aligned}
    \| \mathcal{E}_{L-1}(t)\|_2 &\leq e^{-\eta_{\Psi} t} \|\mathcal{E}_{L-1}(0)\|_2 + \varphi B_{L-1} \left(1 - e^{-\eta_{\Psi}t} \right) \\
    &\leq e^{-\eta_{\Psi} t} \|\mathcal{E}_{L-1}(0)\|_2 + \varphi B_{L-1}, 
\end{aligned}
\label{eq:error-t-bound-L-1}
\end{equation}
as $1 - e^{-\eta_{\Psi}t} \in [0, 1]$ for $t\geq0$, and $\varphi, B_{L-1} \in \mathbb{R}^+$. Therefore we can further bound $\|P_{L-2}\|_2$ by substituting $A_{L-2}$ and \Eqref{eq:error-t-bound-L-1} into \Eqref{eq:p-norm-bound}:
\begin{equation}
\begin{aligned}
    \|P_{L-2}\|_2 &\leq \eta_{\Psi} A_{L-2} \int_0^T e^{\eta_{\Psi} (t-T)} \left( e^{-\eta_{\Psi} t} \|\mathcal{E}_{L-1}(0)\|_2 + \varphi B_{L-1} \right) dt \\
    &\leq \eta_{\Psi} A_{L-2} e^{-\eta_{\Psi}T} \|\mathcal{E}_{L-1}(0)\|_2 \int_0^T dt + \eta_{\Psi} \varphi A_{L-2} B_{L-1}\int_0^T e^{\eta_{\Psi} (t-T)} dt \\
    &\leq A_{L-2} \left( \eta_{\Psi}Te^{-\eta_{\Psi}T} \|\mathcal{E}_{L-1}(0)\|_2 + \varphi B_{L-1} \left(1 - e^{-\eta_\Psi T} \right)\right).
\end{aligned}
\label{eq:p-weaker-bound}
\end{equation}
We can now evaluate the limit of \Eqref{eq:p-weaker-bound} for $T \to \infty$, obtaining
\begin{equation}
\begin{aligned}
     \lim_{T \to \infty} \| P_{L-2} \|_2 &\leq  \lim_{T \to \infty} A_{L-2} \left( \eta_{\Psi}Te^{-\eta_{\Psi}T} \|\mathcal{E}_{L-1}(0)\|_2 + \varphi B_{L-1} \left(1 - e^{-\eta_\Psi T} \right)\right) \\
     &\le  \varphi A_{L-2} B_{L-1},
\end{aligned}
\end{equation}
and by evaluating the limit $\varphi \to 0$ we finally obtain:
\begin{equation}
    \lim_{\varphi \to 0} \lim_{T \to \infty} \| P_{L-2} \|_2 \leq \lim_{\varphi \to 0} \varphi A_{L-2} B_{L-1} = 0.
\label{eq:p-lim}
\end{equation}
Before proceeding with $Q_{L-2}$, we first write the general bound for the time derivative of $\Psi_\ell^\star$. The latter, by applying the derivative multiplication rule, can be written in general as
\begin{equation}
\begin{aligned}
    \dot{\Psi}^\star_{\ell} &= \frac{d}{dt} \left( \prod_{i=\ell}^{L-1} \Theta_i^\top \right) \\
&= \sum_{j=\ell}^{L-1} \left( \prod_{i=\ell}^{j-1} \Theta_i^\top \right) \dot{\Theta}_j^\top \left( \prod_{k=j+1}^{L-1} \Theta_k^\top \right)\\
&= -\eta_\Theta \sum_{j=\ell}^{L-1} \left( \prod_{i=\ell}^{j-1} \Theta_i^\top \right) \tilde{\nabla}_{\Theta_j}\mathcal{L}^\top\Psi_{j+1}^\star,
\end{aligned}
\label{eq:psi-derivative-expanded}
\end{equation}
and, by applying the triangle inequality and norm submultiplicativity, it can be bounded as follows:
\begin{equation}
\|\dot{\Psi}^\star_{\ell}\|_2 \leq \eta_\Theta \sum_{j=\ell}^{L-1} \left( \prod_{i=\ell}^{j-1} \|\Theta_i^\top\|_2 \right) \|\tilde{\nabla}_{\Theta_j}\mathcal{L}^\top\Psi_{j+1}^\star\|_2.
\label{eq:psi-derivative-expanded-bound}
\end{equation}
Let us assume that \( \exists A_\ell < \infty \) such that
\begin{equation}
\|\Theta_\ell\|_2 \leq A_\ell, \quad \forall \ell \in \{0, \dots, L-1\}, \ \forall t \geq 0,
\label{eq:A-general}
\end{equation}
and \( \exists B_\ell < \infty \) such that
\begin{equation}
\|\tilde{\nabla}_{\Theta_\ell} \mathcal{L}^\top \Psi^\star_{\ell+1}\|_2 \leq B_\ell, \quad \forall \ell \in \{1, \dots, L-1\}, \ \forall t \geq 0.
\label{eq:B-general}
\end{equation}
We can then define the recursive constant bound \(C_\ell\) as 
\begin{equation}
    C_\ell = \sum_{j=\ell}^{L-1} \left( \prod_{i=\ell}^{j-1} A_i \right) B_j,
\label{eq:C-general}
\end{equation}
and write the uniform bound on the norm of \(\dot{\Psi}^\star_{\ell}\) using \Eqref{eq:psi-derivative-expanded-bound} and \Eqref{eq:C-general}:
\begin{equation}
\|\dot{\Psi}^\star_{\ell}\|_2 \leq \eta_\Theta C_\ell.
\label{eq:psi-derivative-expanded-bound-constant}
\end{equation}
We now proceed with $Q_{L-2}$, which can be bounded using \Eqref{eq:psi-derivative-expanded-bound-constant} as
\begin{equation}
\begin{aligned}
    \|Q_{L-2}\|_2 &\leq \int_0^T e^{\eta_{\Psi} (t-T)} \|\dot{\Psi}^\star_{L-2}\|_2 dt\\
    &\leq \eta_\Theta C_{L-2} \int_0^T e^{\eta_{\Psi} (t-T)} dt\\
    &\leq \varphi C_{L-2} (1-e^{-\eta_\Psi T}).
\end{aligned}
\label{eq:q-bound-L-2}
\end{equation}
By taking the limit $T \to \infty$, we obtain
\begin{equation}
    \lim_{T \to \infty} \| Q_{L-2} \|_2 \leq  \lim_{T \to \infty} \varphi C_{L-2} (1-e^{-\eta_\Psi T}) = \varphi C_{L-2},
\end{equation}
and, successively, as $\varphi \to 0$,
\begin{equation}
\lim_{\varphi \to 0} \lim_{T \to \infty} \| Q_{L-2} \|_2 \leq  \lim_{\varphi \to 0} \varphi C_{L-2} = 0.
\label{eq:q-lim}
\end{equation}

Now, by using \Eqref{eq:s-lim}, \Eqref{eq:p-lim}, and \Eqref{eq:q-lim} in \Eqref{eq:spqr-lims-linear} we obtain:
\begin{equation}
    \lim_{\varphi \to 0} \lim_{T \to \infty} \| \mathcal{E}_{L-2}(T) \|_2 = 0,
\end{equation}
completing the demonstration that, under separation of timescales, the tracking error converges to $0$ for $\ell = L-2$ as well.

\paragraph{Tracking Error Convergence at $\ell = L-3$.} To obtain the general formulation allowing us to demonstrate that the convergence guarantee holds for the entire network, we need to prove it for layer $\ell = L-3$ as well, as the tracking error at $\ell = L-2$ still inherits a null $P$ term from the boundary conditions. Thus, it does not fully reflect the general case, where the $P$ term of each layer recursively incorporates the one of the layer above, generating the polynomial memory term that appears in the general formulation.

Considering now the layer $\ell = L-3$, \Eqref{eq:conv-proof-error-general-form} takes the following form:
\begin{equation}
\begin{aligned}
\mathcal{E}_{L-3} (T) &= S_{L-3}+P_{L-3}-Q_{L-3}\\
&= e^{-\eta_{\Psi} T} \mathcal{E}_{L-3} (0)
+ \eta_{\Psi}\int_0^T e^{\eta_{\Psi} (t-T)} \Theta_{L-3}^\top \mathcal{E}_{L-2} dt - \int_0^T e^{\eta_{\Psi} (t-T)} \dot{\Psi}^\star_{L-3} dt .
\end{aligned}
\end{equation}
Again, we need to demonstrate that in the limit $T \to \infty$, if $\varphi \to 0$, then $\mathcal{E}_{L-3} \to 0$. As done previously, we can equivalently show that
\begin{equation}
\lim_{\varphi \to 0} \lim_{T \to \infty} \| \mathcal{E}_{L-3}(T) \|_2 
\leq 
\lim_{\varphi \to 0} \lim_{T \to \infty} \Big( \|S_{L-3}\|_2 + \|P_{L-3}\|_2 + \|Q_{L-3}\|_2 \Big)
= 0 .
\label{eq:spqr-lim-L-3}
\end{equation}
Starting with $S_{L-3}$, we again have:
\begin{equation}
    \lim_{T \to \infty} \| S_{L-3} \|_2  = \lim_{T \to \infty} e^{-\eta_{\Psi} T} \| \mathcal{E}_{L-3} (0) \|_2 = 0, 
\label{eq:s-lim-L-3}
\end{equation}
independently of $\varphi$. Proceeding with $P_{L-3}$, we directly write its norm bound:
\begin{equation}
    \|P_{L-3}\|_2 \leq \eta_{\Psi} A_{L-3} \int_0^T e^{\eta_{\Psi} (t-T)} \| \mathcal{E}_{L-2} \|_2 dt.
\label{eq:p-norm-L-3}
\end{equation}
From the proof derived at layer $\ell = L-2$, we have that:
\begin{equation}
\begin{aligned}
\| \mathcal{E}_{L-2} (T) \|_2 \leq\;& e^{-\eta_{\Psi} T}\|\mathcal{E}_{L-2} (0) \|_2 \\
&+ A_{L-2} \left( \eta_{\Psi}Te^{-\eta_{\Psi}T} \|\mathcal{E}_{L-1}(0)\|_2 + \varphi B_{L-1} \left(1 - e^{-\eta_\Psi T} \right)\right) \\
&+ \varphi C_{L-2}(1-e^{-\eta_\Psi T}),
\end{aligned}
\end{equation}
which can be used to further bound $P_{L-3}$, by considering the error at a general time $T=t$. Therefore, we can now write \Eqref{eq:p-norm-L-3} as follows:
\begin{equation}
\begin{aligned}
\|P_{L-3}\|_2 \leq\;& \eta_{\Psi} A_{L-3} \int_0^T e^{\eta_{\Psi} (t-T)}
e^{-\eta_{\Psi} t}\|\mathcal{E}_{L-2} (0) \|_2 \, dt \\
&+ \eta_{\Psi} A_{L-3} A_{L-2} \int_0^T e^{\eta_{\Psi} (t-T)}
\left( \eta_{\Psi} t e^{-\eta_{\Psi} t} \|\mathcal{E}_{L-1}(0)\|_2
+ \varphi B_{L-1} (1 - e^{-\eta_\Psi t}) \right) dt \\
&+ \eta_{\Psi} A_{L-3} \varphi C_{L-2} \int_0^T e^{\eta_{\Psi} (t-T)}
(1-e^{-\eta_\Psi t}) \, dt,
\end{aligned}
\end{equation}
resulting in:
\begin{equation}
\begin{aligned}
\|P_{L-3}\|_2 \leq\;& \eta_{\Psi} A_{L-3} e^{-\eta_{\Psi} T}\|\mathcal{E}_{L-2} (0) \|_2 \ \int_0^T dt \\
&+ \eta_{\Psi}^2 A_{L-3} A_{L-2} e^{-\eta_{\Psi}T} \|\mathcal{E}_{L-1}(0)\|_2\int_0^T t dt\\
&+ \eta_{\Psi} A_{L-3} A_{L-2} \varphi B_{L-1} \left( \int_0^T e^{\eta_{\Psi} (t-T)} dt - e^{-\eta_\Psi T} \int_0^T dt \right) \\
&+ \eta_{\Psi} A_{L-3} \varphi C_{L-2} \left( \int_0^T e^{\eta_{\Psi} (t-T)} dt - e^{-\eta_\Psi T} \int_0^T dt \right).
\end{aligned}
\end{equation}
Proceeding by evaluating the integrals, we obtain
\begin{equation}
\begin{aligned}
\|P_{L-3}\|_2 \leq\;& \eta_{\Psi} A_{L-3} T e^{-\eta_{\Psi} T} \left( \|\mathcal{E}_{L-2} (0) \|_2 + A_{L-2}\frac{\eta_{\Psi}T}{2}  \|\mathcal{E}_{L-1}(0)\|_2 \right) \\
&+ \varphi A_{L-3} \left(A_{L-2} C_{L-1}+ C_{L-2} \right) \left(1 - e^{-\eta_{\Psi} T} \left( 1 + \eta_{\Psi} T \right) \right),
\end{aligned}
\label{eq:p-weaker-bound-L-3}
\end{equation}
as \(B_\ell = C_\ell\) for \(\ell=L-1\). Taking the limit \(T \to \infty\) of \(\|P_{L-3}\|_2\), we obtain
\begin{equation}
\begin{aligned}
\lim_{T \to \infty } \|P_{L-3}\|_2 \leq \varphi A_{L-3} \left( A_{L-2} C_{L-1}+ C_{L-2}\right),
\end{aligned}
\end{equation}
and taking the limit \(\varphi \to 0\) finally results in
\begin{equation}
\begin{aligned}
\lim_{\varphi \to 0 } \lim_{T \to \infty } \|P_{L-3}\|_2 \leq \lim_{\varphi \to 0 }\varphi A_{L-3} \left( A_{L-2} C_{L-1} + C_{L-2}\right) = 0.
\end{aligned}
\label{eq:p-lim-L-3}
\end{equation}
Considering now $Q_{L-3}$, we bound its time derivative $\dot{\Psi}_{L-3}^\star$, obtaining
\begin{equation}
\begin{aligned}
\|Q_{L-3}\|_2 & \leq \int_0^T e^{\eta_{\Psi} (t-T)} \|\dot{\Psi}_{L-3}^\star\|_2 dt\\
    &\leq \eta_\Theta C_{L-3} \int_0^T e^{\eta_{\Psi} (t-T)} dt\\
    &\leq \varphi C_{L-3} (1-e^{-\eta_\Psi T}).
\end{aligned}
\label{eq:q-bound-L-3}
\end{equation}
By first taking the limit $T \to \infty$, we obtain
\begin{equation}
\lim_{T \to \infty} \| Q_{L-3} \|_2 
\leq \lim_{T \to \infty} \varphi C_{L-3} (1-e^{-\eta_\Psi T})
= \varphi C_{L-3},
\end{equation}
taking then the limit $\varphi \to 0$, we obtain
\begin{equation}
\lim_{\varphi \to 0} \lim_{T \to \infty} \| Q_{L-3} \|_2 
\leq \lim_{\varphi \to 0} \varphi C_{L-3}
= 0.
\label{eq:q-lim-L-3}
\end{equation}
Finally, we now substitute 
\Eqref{eq:s-lim-L-3}, \Eqref{eq:p-lim-L-3}, and \Eqref{eq:q-lim-L-3} into \Eqref{eq:spqr-lim-L-3}, demonstrating that the tracking error at layer $\ell = L-3$ also converges to $0$ in the limit, under separation of timescales:
\begin{equation}
\lim_{\varphi \to 0} \lim_{T \to \infty} \| \mathcal{E}_{L-3}(T) \|_2 =  0.
\end{equation}

\paragraph{Convergence Generalization.}
We can now generalize the results we obtained for the previous steps, starting from the general bound on the $\ell$-th layer tracking-error norm:
\begin{equation}
\lim_{\varphi \to 0} \lim_{T \to \infty} \| \mathcal{E}_{\ell}(T) \|_2
\leq \lim_{\varphi \to 0} \lim_{T \to \infty}
\left(
\|S_{\ell}\|_2 + \|P_{\ell}\|_2  + \|Q_{\ell}\|_2\right).
\label{eq:tracking-error-general-bound}
\end{equation}
As we have derived before, we have that:
\begin{equation}
    \|S_\ell\|_2 = e^{-\eta_{\Psi} T}\| \mathcal{E}_{\ell} (0) \|_2,
\end{equation}
representing the vanishing initial condition error, always satisfying:
\begin{equation}
    \lim_{T \to \infty} \|S_\ell\|_2 = \lim_{T \to \infty} e^{-\eta_{\Psi} T}\| \mathcal{E}_{\ell} (0) \|_2 = 0 ,\quad \forall \ell \in \{1, \dots,L-1\}.
\label{eq:s-general-convergence}
\end{equation}
Continuing with $\|P_\ell\|_2$, we observe that the bounds in \Eqref{eq:p-weaker-bound} and \Eqref{eq:p-weaker-bound-L-3} share the same structure once each lag contribution is relaxed to its limiting form, since $1 - e^{-\eta_\Psi T}\omega(T) \leq 1 - e^{-\eta_\Psi T}$ for any polynomial $\omega(T) \geq 1$. Therefore, we can write the general recursive formulation as follows:
\begin{equation}
    \|P_\ell\|_2 \leq \underbrace{e^{-\eta_\Psi T}\xi_\ell(T)}_{\text{Memory Term}} + \underbrace{\varphi D_\ell \left( 1 - e^{-\eta_\Psi T} \right)}_{\text{Lag Term}},
\label{eq:general-p-bound}
\end{equation}
where $\xi_\ell(T)$ is the memory term recursively incorporating initial condition errors from higher layers, represented by the following polynomial function in $T$ of degree $L-\ell-1$:
\begin{equation}
 \xi_\ell(T)=\sum_{i=\ell+1}^{L-1} \left(\prod_{j=\ell}^{i-1} A_j\right) \frac{(\eta_\Psi T)^{i-\ell}}{(i-\ell)!}  \|\mathcal{E}_i(0)\|_2.
\label{eq:phi-poly}
\end{equation}
We can see the pattern originating \Eqref{eq:phi-poly} by observing the definition of $P_\ell$ in \Eqref{eq:spqr}, where its norm is constrained by the tracking error of the subsequent layer, $\mathcal{E}_{\ell+1}$, whose bound can be expressed in terms of bounds on $S_{\ell+1}, P_{\ell+1}, Q_{\ell+1}$. The terms derived from $Q_{\ell+1}$ and from the lag component of $P_{\ell+1}$ contribute to the lag term of $P_\ell$, while $S_{\ell+1}$ and the memory component of $P_{\ell+1}$ form $\xi_\ell(T)$. Because the forward weights and gradients are assumed to be bounded by constant values, the latter can be factored out of the integral at each recursion step. Therefore, the integration repeatedly acts upon the time variable $t$, resulting in the factorial and polynomial structures in \Eqref{eq:phi-poly}. The lag term of \Eqref{eq:general-p-bound} is instead characterized by the tracking bound-constant $D_\ell$, which recursively incorporates the bounds on the drift of the forward weights of the higher layers, defined as
\begin{equation}
    D_\ell = A_\ell \left( D_{\ell+1} + C_{\ell+1} \right),
\end{equation}
with $D_{L-1} = 0$. We can now see that, in the limit $T \to \infty$, the memory component of \Eqref{eq:general-p-bound} is suppressed by the exponential term $e^{-\eta_\Psi T}$, which eventually overcomes the polynomial $\xi_\ell(T)$, while the lag term converges to $\varphi D_\ell$:
\begin{equation}
    \lim_{T \to \infty} \|P_\ell\|_ 2 \leq \lim_{T \to \infty} \Big( e^{-\eta_\Psi T}\xi_\ell(T) + \varphi D_\ell \big( 1 - e^{-\eta_\Psi T}\big) \Big) = \varphi D_\ell.
\end{equation}
By taking the limit $\varphi \to 0$, we therefore have that:
\begin{equation}
    \lim_{\varphi \to 0} \lim_{T \to \infty} \|P_\ell\|_2 \leq  \lim_{\varphi \to 0} \varphi D_\ell = 0 ,\quad \forall \ell \in \{1, \dots,L-1\}.
\label{eq:p-general-convergence}
\end{equation}
For the term \(\|Q_\ell\|_2\), \Eqref{eq:psi-derivative-expanded-bound-constant} gives the general bound
\begin{equation}
\|Q_\ell\|_2 \leq \varphi C_\ell \left(1 - e^{-\eta_\Psi T}\right),
\end{equation}
and taking first the limit \(T \to \infty\) and subsequently \(\varphi \to 0\), we obtain
\begin{equation}
\lim_{\varphi \to 0} \lim_{T \to \infty} \|Q_\ell\|_2 
\leq 
\lim_{\varphi \to 0} \varphi C_\ell = 0,
\quad \forall \ell \in \{1, \dots, L-1\}.
\label{eq:q-general-convergence}
\end{equation}

Finally, we conclude the proof by applying \Eqref{eq:s-general-convergence}, \Eqref{eq:p-general-convergence}, and \Eqref{eq:q-general-convergence} to \Eqref{eq:tracking-error-general-bound}, obtaining
\begin{equation}
    \lim_{\varphi \to 0} \lim_{T \to \infty} \| \mathcal{E}_{\ell}(T) \|_2 = 0, \quad \forall \ell \in \{1, \dots, L-1\}.
\label{eq:induction}
\end{equation}
This completes the proof showing that, as $T \to \infty$, a separation of timescales is a sufficient condition for the feedback matrices to converge to the chain of transposed forward weights throughout the network, provided that both the gradients and the network parameters remain bounded. Following from \Eqref{eq:induction}, we have that
\begin{equation}
    \lim_{\varphi \to 0} \lim_{T \to \infty} \Psi_\ell = \Psi_\ell^\star,
\end{equation}
demonstrating that (linear) BP's chain of transposed forward weights corresponds to the non-stationary fixed point for the dynamics of DFP's feedback matrices. In the limit of infinite timescale separation ($\varphi \to 0$), DFP updates converge exactly to BP updates under the linear regime, and under the nonlinear regime, this equivalence holds up to the local Jacobians of the activation functions. (Note that, in practice, for sufficiently small $\varphi$, this condition is already satisfied after a finite number of optimization steps and does not require taking the limits $T \to \infty$ and $\varphi \to 0$, as shown in Figure~\ref{fig:alignment}.)

\subsection{Error Analysis in the Nonlinear Regime}
\label{app:nonlinear_error}

In this appendix, we extend the analysis of Appendix~\ref{app:convergence} by bounding the deviation of DFP's gradient from the one delivered by BP in the nonlinear regime, both with feedback weights at equilibrium and in the more realistic presence of a tracking error. Throughout the analysis, we assume that the activation derivative, wherever defined, lies in $[0,1]$. This condition is fully satisfied by ReLU and LeakyReLU, and the assumption fully reflects the experimental setting used throughout this work for DFP, as described in Appendix~\ref{app:training}.

\subsubsection{Exact Error Derivation and Upper Bound}

Let us assume fully converged feedback matrices $\Psi_\ell^\star$ at every layer $\ell$ of a fully-connected network (or equivalently of a convolutional network under the block-Toeplitz representation). We start by expressing the BP gradient in a form that isolates the layer-wise projection. For a cleaner derivation, we work with the diagonal matrix form of the activation derivative rather than with its vector form, defining
\begin{equation}
    \Lambda_\ell = \mathrm{diag}\left(\phi'(\hat{x}_\ell)\right),
\end{equation}
so that the element-wise gating of \Eqref{eq:prod_nonlinear_bp} becomes a standard matrix product. Following \Eqref{eq:prod_nonlinear_bp}, we then write $\delta_\ell = \Lambda_\ell J_\ell \delta_L$, where
\begin{equation}
    J_\ell = \Theta_\ell^\top \prod_{i=\ell+1}^{L-1} \Lambda_i \Theta_i^\top
\label{eq:bp-jacobian}
\end{equation}
is the mapping carrying the output gradient $\delta_L$ to layer $\ell$ before the local gating by $\Lambda_\ell$, with the boundary condition $J_L = I$. Analogously, by \Eqref{eq:dfa-surrogate}, DFP at equilibrium computes $\tilde{\delta}_\ell = \Lambda_\ell \Psi_\ell^\star \delta_L$. Since the local gating $\Lambda_\ell$ and the output gradient $\delta_L$ are common to both BP and DFP, we define the gradient error between them at layer $\ell$ directly at the level of their projection mappings
\begin{equation}
    \Omega_\ell = J_\ell - \Psi_\ell^\star.
\label{eq:omega_def}
\end{equation}
We now proceed as in the proof of Appendix~\ref{app:convergence}, showing how the error grows when moving away from the last layer, to then build a general formulation allowing for explicit bounds on its growth. Starting at the output layer, we have the trivial case
\begin{equation}
    \Omega_L = I - I = 0,
\end{equation}
since $J_L = \Psi_L^\star = I$ by the boundary definitions and the linearity of the output layer. Proceeding with layer $L-1$, we encounter a second trivial case,
\begin{equation}
    \Omega_{L-1} = \Theta_{L-1}^\top - \Theta_{L-1}^\top = 0,
\end{equation}
following the definition of $\Psi_{L-1}^\star$ in \Eqref{eq:psi_star}. Moving to layer $L-2$, the first nonzero error appears,
\begin{equation}
\begin{aligned}
    \Omega_{L-2} &= \Theta_{L-2}^\top \Lambda_{L-1} \Theta_{L-1}^\top - \Theta_{L-2}^\top \Theta_{L-1}^\top \\
    &= \Theta_{L-2}^\top \left(\Lambda_{L-1} - I\right) \Theta_{L-1}^\top.
\end{aligned}
\end{equation}
Proceeding with layer $L-3$, the error is
\begin{equation}
    \Omega_{L-3} = \Theta_{L-3}^\top \Lambda_{L-2} \Theta_{L-2}^\top \Lambda_{L-1} \Theta_{L-1}^\top - \Theta_{L-3}^\top \Theta_{L-2}^\top \Theta_{L-1}^\top.
\end{equation}
As we can notice, the two mappings now differ in two gates, $\Lambda_{L-2}$ and $\Lambda_{L-1}$. To separate their contributions, we introduce the auxiliary term
\begin{equation}
    H = \Theta_{L-3}^\top \Theta_{L-2}^\top \Lambda_{L-1} \Theta_{L-1}^\top,
\end{equation}
namely the chain in which only the first gate $\Lambda_{L-2}$ is dropped. We can then add and subtract the auxiliary term, obtaining
\begin{equation}
\begin{aligned}
    \Omega_{L-3} &= J_{L-3} - H + H - \Psi_{L-3}^\star \\
    &= \Theta_{L-3}^\top \left(\Lambda_{L-2} - I\right) \Theta_{L-2}^\top \Lambda_{L-1} \Theta_{L-1}^\top + \Theta_{L-3}^\top \Theta_{L-2}^\top \left(\Lambda_{L-1} - I\right) \Theta_{L-1}^\top,
\end{aligned}
\end{equation}
where the first term isolates the contribution of the missing gate $\Lambda_{L-2}$ and the second that of $\Lambda_{L-1}$.
Lastly, we explicitly show the error for layer $L-4$, to make the trend of the expansion more intuitive. Here, the DFP and BP gradients differ by three derivative terms, $\Lambda_{L-3}$, $\Lambda_{L-2}$, and $\Lambda_{L-1}$, with the error being
\begin{equation}
    \Omega_{L-4}= \Theta_{L-4}^\top \Lambda_{L-3} \Theta_{L-3}^\top \Lambda_{L-2} \Theta_{L-2}^\top \Lambda_{L-1} \Theta_{L-1}^\top - \Theta_{L-4}^\top \Theta_{L-3}^\top \Theta_{L-2}^\top \Theta_{L-1}^\top.
\end{equation}
To separate again the derivative contributions, we introduce the auxiliary terms
\begin{equation}
    H_1 = \Theta_{L-4}^\top \Theta_{L-3}^\top \Lambda_{L-2} \Theta_{L-2}^\top \Lambda_{L-1} \Theta_{L-1}^\top,
\end{equation}
and
\begin{equation}
    H_2 = \Theta_{L-4}^\top \Theta_{L-3}^\top \Theta_{L-2}^\top \Lambda_{L-1} \Theta_{L-1}^\top,
\end{equation}
corresponding to the chains where only the first gate and the first two gates are dropped, respectively. Adding and subtracting both auxiliary terms, we obtain
\begin{equation}
\begin{aligned}
    \Omega_{L-4} &= J_{L-4} - H_1 + H_1 - H_2 + H_2 - \Psi_{L-4}^\star \\
    &= \Theta_{L-4}^\top \left(\Lambda_{L-3} - I\right) \Theta_{L-3}^\top \Lambda_{L-2} \Theta_{L-2}^\top \Lambda_{L-1} \Theta_{L-1}^\top \\
    &\quad + \Theta_{L-4}^\top \Theta_{L-3}^\top \left(\Lambda_{L-2} - I\right) \Theta_{L-2}^\top \Lambda_{L-1} \Theta_{L-1}^\top \\
    &\quad + \Theta_{L-4}^\top \Theta_{L-3}^\top \Theta_{L-2}^\top \left(\Lambda_{L-1} - I\right) \Theta_{L-1}^\top,
\end{aligned}
\end{equation}
where each term isolates the contribution of one missing gate.

Now, we can finally write the general formulation for the gradient mapping error at an arbitrary layer $\Omega_{L-\ell}$, as follows:
\begin{equation}
    \Omega_{L-\ell} = \sum_{j=L-\ell+1}^{L-1} \Biggl(\prod_{k=L-\ell}^{j-1} \Theta_k^\top\Biggr) \left(\Lambda_j - I\right) \Biggl(\Theta_j^\top \prod_{i=j+1}^{L-1} \Lambda_i \Theta_i^\top\Biggr),
\label{eq:exact-ideal}
\end{equation}
where the sum runs over the $\ell-1$ missing gates, the products expand from left to right in ascending index, and an empty product equals the identity. 

The error derived so far, however, assumes perfectly converged feedback matrices. Relaxing this assumption, we characterize the exact deviation of the feedback matrix $\Psi_{L-\ell}$ from the BP mapping. Starting from the definition in \Eqref{eq:omega_def}, we can add and subtract $\Psi_{L-\ell}$, obtaining
\begin{equation}
    \Omega_{L-\ell} = J_{L-\ell} - \Psi_{L-\ell} + \Psi_{L-\ell} - \Psi_{L-\ell}^\star.
\end{equation}
Rearranging the terms and recalling the tracking error definition in \Eqref{eq:conv-proof-error-def}, we can write
\begin{equation}
    J_{L-\ell} - \Psi_{L-\ell} = \Omega_{L-\ell} - \mathcal{E}_{L-\ell},
\label{eq:exact-real}
\end{equation}
which, substituting the general formulation in \Eqref{eq:exact-ideal}, results in
\begin{equation}
    J_{L-\ell} - \Psi_{L-\ell} = \sum_{j=L-\ell+1}^{L-1} \left[\Biggl(\prod_{k=L-\ell}^{j-1} \Theta_k^\top\Biggr) \left(\Lambda_j - I\right) \Biggl(\Theta_j^\top \prod_{i=j+1}^{L-1} \Lambda_i \Theta_i^\top\Biggr)\right] - \mathcal{E}_{L-\ell}.
\label{eq:DFP-true-error}
\end{equation}

Now that we have derived the exact error between the two gradient mappings, we can proceed by bounding it as follows. First, by taking the spectral norm of \Eqref{eq:exact-real} and applying the triangle inequality we obtain
\begin{equation}
\begin{aligned}
    \left\|J_{L-\ell} - \Psi_{L-\ell}\right\|_2 &= \left\|\Omega_{L-\ell} - \mathcal{E}_{L-\ell}\right\|_2 \\
    &\leq \left\|\Omega_{L-\ell}\right\|_2 + \left\|\mathcal{E}_{L-\ell}\right\|_2.
\label{eq:real_bound}
\end{aligned}
\end{equation}
Let us define the largest singular value over the entire weight chain as
\begin{equation}
    \gamma = \max_{0 \leq k \leq L-1} \|\Theta_k^\top\|_2.
\label{eq:gamma}
\end{equation}
Then, under the nonlinear activations assumption initially stated, the activation function derivatives are at most one, and thus $\|\Lambda_j\|_2 \leq 1$ for every layer $j$. Since $J_{L-\ell}$ contains exactly $\ell$ weight factors being multiplied (\Eqref{eq:bp-jacobian}), applying the submultiplicativity of the spectral norm and $\|\Lambda_i\|_2 \leq 1$ allows us to write
\begin{equation}
\begin{aligned}
    \|J_{L-\ell}\|_2 &\leq \|\Theta_{L-\ell}^\top\|_2 \prod_{i=L-\ell+1}^{L-1} \|\Lambda_i\|_2 \, \|\Theta_i^\top\|_2 \\
    &\leq \prod_{k=L-\ell}^{L-1} \|\Theta_k^\top\|_2.
\label{eq:j-bound}
\end{aligned}
\end{equation}
Analogously, $\Psi_{L-\ell}^\star$ contains the same $\ell$ weight factors without the gates (\Eqref{eq:psi_star}), and thus
\begin{equation}
    \|\Psi_{L-\ell}^\star\|_2 \leq \prod_{k=L-\ell}^{L-1} \|\Theta_k^\top\|_2.
\label{eq:psi-bound}
\end{equation}
We can now use the definition in \Eqref{eq:gamma} to further bound \Eqref{eq:j-bound} and \Eqref{eq:psi-bound} as
\begin{equation}
  \|J_{L-\ell}\|_2 \leq \gamma^{\ell}, \qquad \|\Psi_{L-\ell}^\star\|_2 \leq \gamma^{\ell}.
\label{eq:gamma-bounds}
\end{equation}
Now, we can substitute \Eqref{eq:gamma-bounds} in \Eqref{eq:real_bound}, obtaining
\begin{equation}
\begin{aligned}
    \left\|J_{L-\ell} - \Psi_{L-\ell}\right\|_2 &\leq \|J_{L-\ell}\|_2 + \|\Psi_{L-\ell}^\star\|_2 + \left\|\mathcal{E}_{L-\ell}\right\|_2 \\
    &\leq 2\,\gamma^{\ell} + \left\|\mathcal{E}_{L-\ell}\right\|_2.
\label{eq:final-bound}
\end{aligned}
\end{equation}

We now focus on the behavior of the exponential term in \Eqref{eq:final-bound}, as the tracking error term is already discussed in Appendix~\ref{app:convergence}. Since it depends on the forward weights only through their largest singular value $\gamma$, whenever $\gamma > 1$ the term $\gamma^{\ell}$ grows exponentially with the distance $\ell$ from the output layer. For $\gamma \leq 1$, the bound instead loses its discriminative meaning. When $\gamma = 1$, the exponential term reduces to $1$, leaving only the constant $2$, which is satisfied trivially by any pair of mappings of norm at most one. When $\gamma < 1$, the bound vanishes with depth, but only because both mappings vanish as $\|J_{L-\ell}\|_2 \leq \gamma^{\ell}$ and $\|\Psi_{L-\ell}^\star\|_2 \leq \gamma^{\ell}$, recovering the classical vanishing gradient problem rather than any meaningful agreement between the two. The informative content of the bound therefore lies in the exponential regime, showing that controlling the spectral norms of the forward weights prevents the depth-dependent amplification of the upper bound on the nonlinear approximation error.

This motivates the orthogonality loss of \Eqref{eq:orth-loss} as a principled and essential component of DFP, as it drives the forward weights toward orthogonality and keeps $\gamma$ close to one, consistent with the well-conditioned feedback spectrum reported in Appendix~\ref{app:feedback-orth-norm}, ultimately resulting in better performance, as shown in Appendix~\ref{app:empirical_validation}. The tracking term instead motivates the exact initialization mentioned in Appendix~\ref{app:training}. Initializing the forward weights orthogonally keeps $\gamma$ close to one from the beginning of training, while initializing the feedback matrices as \Eqref{eq:psi_star} sets $\mathcal{E}_{L-\ell} = 0$ at every layer. In contrast to the orthogonality loss, the ablations in Appendix~\ref{app:empirical_validation} show that this initialization is not essential for the final performance, as randomly initialized feedback matrices converge to the same accuracy. It is nevertheless a principled choice that improves DFP's performance from the beginning of training without affecting its computational complexity. Indeed, in Appendix~\ref{app:empirical_validation} we show empirically that a random initialization starts from a lower initial accuracy, consistent with the nonzero tracking term predicted by \Eqref{eq:exact-real}, which eventually fades away during training, as discussed in Appendix~\ref{app:convergence}.

\subsubsection{Empirical Validation}
\label{app:empirical_validation}
In this section, we empirically validate the previous derivations, showing that the impact of the exact initialization (orthogonal forward weights and feedback matrices at their equilibrium) and of the orthogonality loss follows the predictions. 

\begin{figure*}
  \centering
  \includegraphics[width=0.99\textwidth]{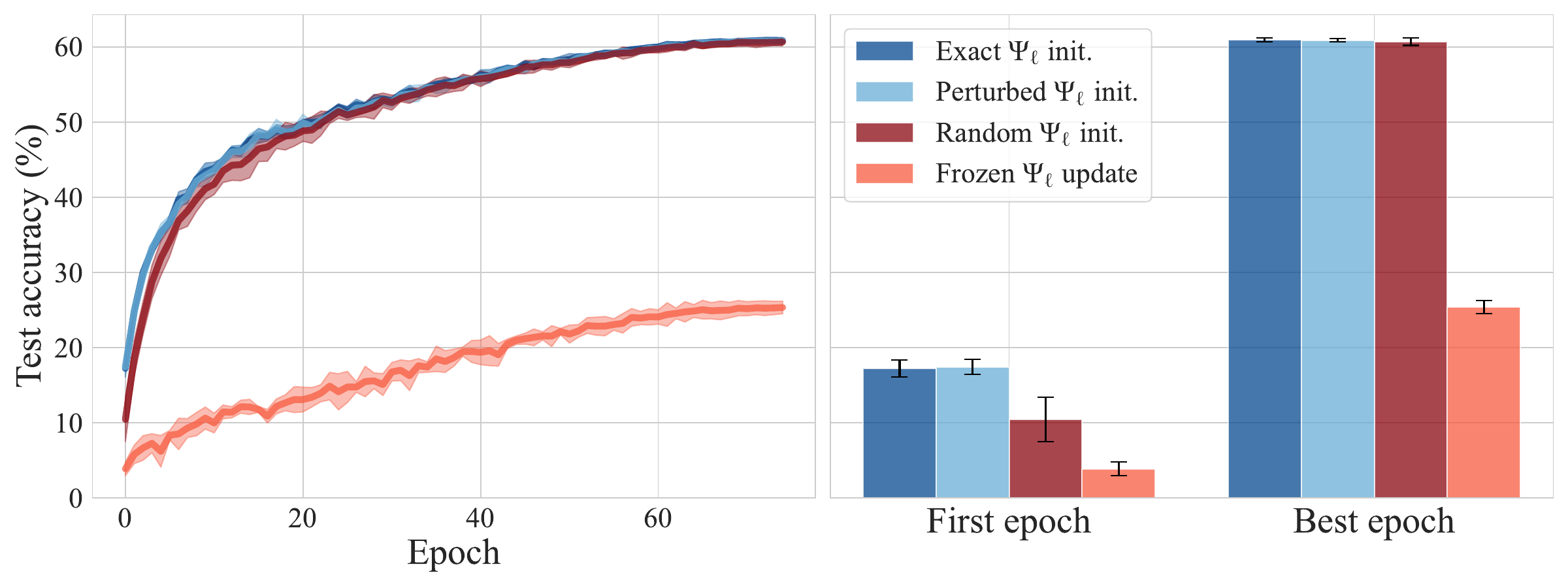}
    \caption{Test accuracy of DFP on VGG-9 (CIFAR-100) over training (left) and at the first and best epoch (right), for exact, perturbed, and random feedback initialization, and for frozen feedback with exact initialization. Mean and standard deviation over five seeds, with orthogonality loss used in all configurations. Random initialization only delays convergence, while freezing the feedback update is catastrophic even when exact initialization is used.}
\label{fig:init_ablations}
\end{figure*}
The left pane of Figure~\ref{fig:init_ablations} shows the test accuracy of DFP on a VGG-9 network trained on CIFAR-100 over five seeds, with the orthogonality loss used in all configurations. Perturbing the exact initialization leaves the performance trajectory unchanged, while a fully random initialization alters it only during the early epochs. In contrast, keeping the exact initialization but disabling the feedback update severely degrades training. The right pane zooms in on the first and best epochs for comparison. As we can see, DFP is robust to small perturbations, fully recovering its performance after just the first epoch of training. The random initialization is visibly lower, as predicted by the tracking term in \Eqref{eq:final-bound}, while disabling the feedback update results in an even lower performance after the first epoch of training. DFP exhibits robustness even with randomly initialized feedback matrices, recovering full performance as predicted by the convergence analysis in Appendix~\ref{app:convergence}. Indeed, DFP's feedback matrices have the same fixed point regardless of the network's nonlinearity. Thus, a random initialization simply introduces a larger tracking error relative to their moving equilibrium, which we have demonstrated nevertheless fades away. Lastly, the frozen configuration, which corresponds to DFA initialized with DFP's exact initialization, suffers drastically as the forward weights move away from the initial equilibrium. These results show that DFP does not merely maintain an initially correct feedback mapping, but learns it from independently initialized pathways, with the exact initialization only accelerating the process without affecting the computational complexity of training.

\begin{table*}[h]
\centering
\caption{Top-1 accuracy (mean $\pm$ standard deviation over 5 seeds) on CIFAR-100 with VGG-9 when DFP's exact initialization and orthogonality loss are applied to DFA and GrAPE. DFP's original configuration already includes both components, hence its first and last entries coincide.}
\begin{tabular}{l ccc}
\toprule
\% Accuracy & Original configuration & Exact $\Psi_\ell$ initialization & Exact $\Psi_\ell$ initialization + $\mathcal{L}_\perp$ \\
\midrule
DFA   & 41.41$^{\pm0.88}$ & 23.68$^{\pm3.19}$ & 24.75$^{\pm0.52}$ \\
GrAPE & 49.36$^{\pm0.22}$ & 36.62$^{\pm4.74}$ & 55.51$^{\pm0.26}$ \\
DFP   & 60.92$^{\pm0.28}$ & 49.28$^{\pm0.46}$ & 60.92$^{\pm0.28}$ \\
\bottomrule
\end{tabular}
\label{tab:init_orth_ablation}
\end{table*}
Table~\ref{tab:init_orth_ablation} shows that DFP's exact initialization and orthogonality loss do not transfer the same benefits to other direct feedback methods. For DFA, the exact initialization is catastrophic, dropping its accuracy from $41.41\%$ to $23.68\%$. Since DFA's forward weights tend to align with their fixed feedback connections, initializing the latter as the transposed chain of the initial forward weights anchors the network to its own initial configuration, discouraging it from moving away from where it started. The exact initialization also hurts GrAPE, lowering it from $49.36\%$ to $36.62\%$, as its feedback matrices are trained toward an unbiased estimate of the true Jacobian and now start in a state most likely inconsistent with their estimator, which must first be unlearned. Adding the orthogonality loss leaves DFA essentially unchanged, while it benefits GrAPE, as its estimator now incorporates part of the initialization as well, but it nevertheless remains more than five points below DFP in the identical setting. The two components are thus principled ingredients of DFP's dynamics, but arbitrary features for methods they were not derived from.

\begin{figure*}
  \centering
  \includegraphics[width=0.99\textwidth]{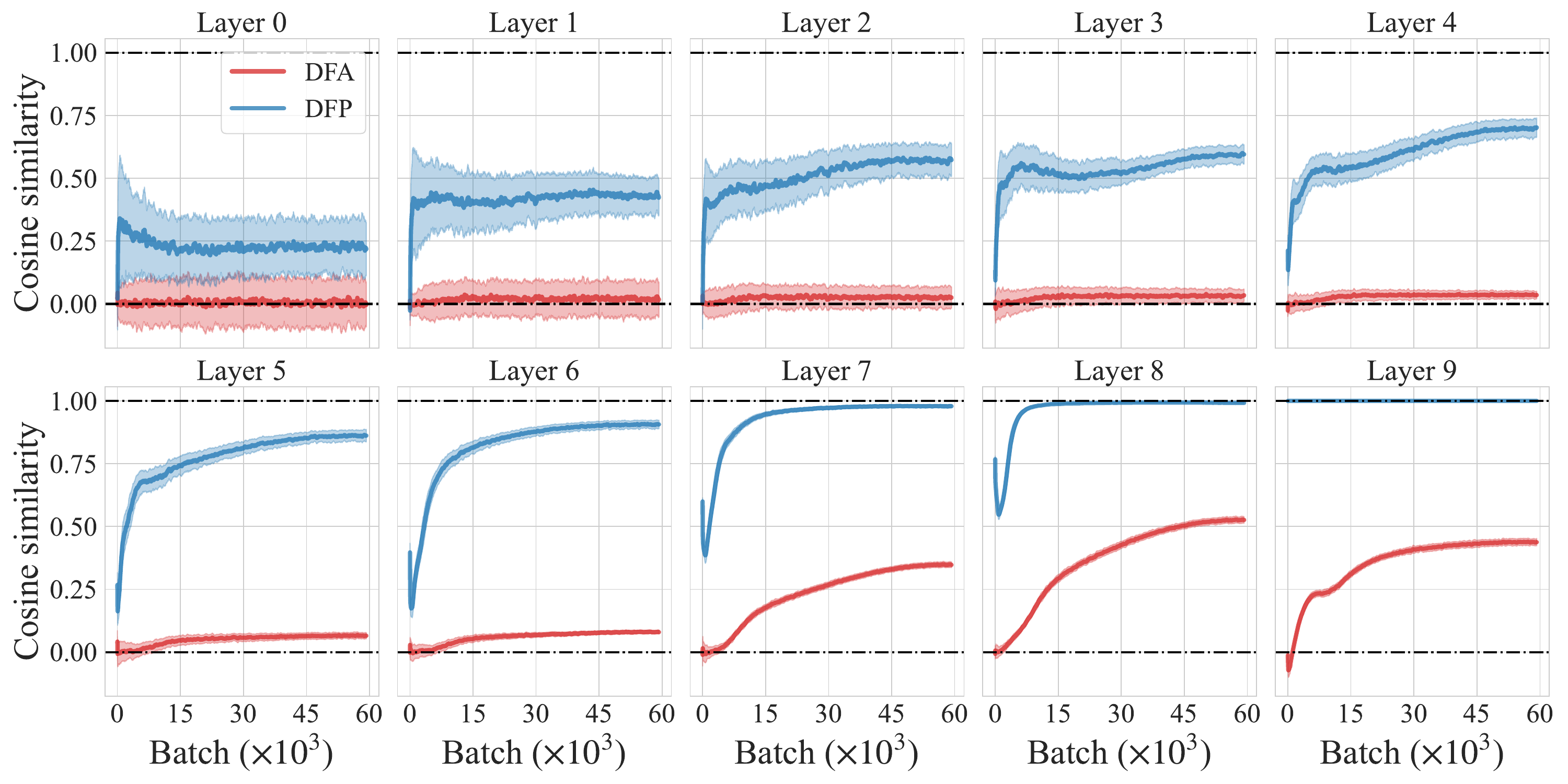}
    \caption{Per-layer cosine similarity between the BP gradients and DFP's (blue) and DFA's (red) ones for a VGG-11 trained on CIFAR-100, using the same training settings and hyperparameters as Table~\ref{tab:results_more_complex} ($\varphi \approx 0.16$). DFP aligns perfectly at the layer closest to the output and degrades with depth while maintaining an alignment well above zero, whereas DFA remains close to zero in most layers.}
\label{fig:alignment_vgg11}
\end{figure*}
Lastly, we extend the gradient alignment analysis of Figure~\ref{fig:alignment} to a realistic training scenario. We measure the cosine similarity between the BP gradients and those delivered by DFP and DFA on a VGG-11 network trained on CIFAR-100, following the settings used to obtain Table~\ref{tab:results_more_complex}, averaged over five seeds. We report the per-layer alignment during training in Figure~\ref{fig:alignment_vgg11}, excluding the last layer as, by construction, the alignment is always maximum for both DFA and DFP. The latter attains almost perfect alignment at the layers closest to the output, where the error derived in \Eqref{eq:exact-ideal} has a negligible impact on the gradient direction, and its alignment decays monotonically with the distance from the output layer, consistent with the accumulation of one gate-mismatch term per layer. Yet, it ends above $0.5$ in eight out of ten layers. Even at the earliest layers, the cosine similarity lies above $0.2$, remaining informative and corresponding to a descent direction. A non-informative random direction would result in a similarity of approximately zero, representing orthogonal directions, as is the case for DFA, which remains below $0.1$ at most layers. These results confirm that the tracking dynamics and the error analysis of this appendix extend from the controlled setting of Figure~\ref{fig:alignment} to deep convolutional networks under the full training protocol.

\subsection{Experimental Details}
\label{app:details}

\subsubsection{Training Setup}
\label{app:training}
The experiments presented in Section~\ref{sec:results} span image classification settings of increasing difficulty, from MNIST and Fashion-MNIST \citep{yann2010mnist, xiao2017fashion} to CIFAR-10, CIFAR-100 and Tiny ImageNet \citep{krizhevsky2009learning, le2015tiny}. In the easier settings, a 4-layer MLP and a VGG-7-like architecture are used to compare DFP against BP and the direct feedback algorithms described in Section~\ref{sec:related-work}. In the more complex settings, VGG-9 and VGG-11 \citep{simonyan2015very} and ResNet-20/56 \citep{he2016deep} are used on CIFAR-100 and Tiny ImageNet to compare DFP against DFA, BP, and GrAPE. As no public implementation was available at the time of writing, we reimplemented GrAPE following \citet{caillon2026scaling}, drawing the random perturbations in activity space. Specifically, we follow the original pseudocode, computing one JVP per layer rather than compounding all perturbations in a single forward trace, which minimizes the estimator noise at the cost of roughly one additional forward pass per layer, improving GrAPE's performance. After hyperparameter search, our baseline matches or exceeds the accuracies reported by the original authors in all comparable settings, reaching $35.85\%$ on ResNet-20 with CIFAR-100 against the $24.28\%$ reported for the corresponding BP-free variant. Furthermore, we compare with its BP-free variant as the version with periodic use of BP in its updates reintroduces non-local learning.

All methods are implemented in Python using the PyTorch framework and trained on NVIDIA RTX A6000 GPUs. No normalization layers are used in the MLP and VGG-style networks, whereas the ResNet experiments employ batch normalization, as it is integral to the residual architecture. Forward weights are optimized using the AdamW optimizer \citep{loshchilov2017decoupled}, while the NAdam optimizer \citep{dozat2016incorporating} is used for feedback weights. A cosine annealing learning rate schedule without warm restarts \citep{loshchilov2016sgdr} is applied to both forward and feedback parameters. All datasets are standardized prior to training. For MNIST and Fashion-MNIST, no data augmentation is applied. For CIFAR-10 and CIFAR-100, standard data augmentation is used, including random cropping (size 32 with padding 4) and horizontal flipping with probability 0.5. Tiny ImageNet undergoes a similar augmentation pipeline, consisting of random cropping (size 64 with padding 8) followed by horizontal flipping with probability 0.5. In the MLP and VGG experiments, the batch size is fixed at 64. Training runs for 25 epochs on MNIST and Fashion-MNIST, 50 on CIFAR-10, 75 on CIFAR-100, and 125 on Tiny ImageNet. The activation functions are explored jointly with the hyperparameters, considering LeakyReLU and Tanh, except for DFP, which employs LeakyReLU in all MLP and VGG experiments. For the VGG experiments on Tiny ImageNet, all methods use LeakyReLU, except for DFA, which employs Tanh to avoid collapsing to chance accuracy. The ResNet experiments follow a separate protocol, similar to that of \citet{caillon2026scaling}: a ReLU activation for all methods, a batch size of 128, and 200 epochs with a multi-step learning rate schedule decaying by a factor of 0.2 at epochs 60, 120, and 160. The forward weights are optimized with SGD with momentum 0.9 for BP and with Adam \citep{kingma2015adam} for all other methods, while the feedback weights of DFP and GrAPE are optimized with SGD with momentum 0.9. Lastly, DFP networks use an exact initialization in all classification experiments, that is, orthogonal forward weights and feedback weights that minimize \Eqref{eq:psi-loss}.

\subsubsection{Architectures and Hyperparameters}
\label{app:archs}

\begin{table*}
\caption{Architectural details of the models used in the smaller experiments.}
\centering
\begin{tabular}{lcc}
\hline
 & MLP-4 & VGG-7 \\
\hline
Conv. channels & -- & {[}64, 128, 256, 512{]} \\
Kernel sizes   & -- & {[}3, 3, 3, 3{]} \\
Strides        & -- & {[}1, 1, 1, 1{]} \\
Paddings       & -- & {[}1, 1, 1, 1{]} \\
Pool window    & -- & $2 \times 2$ \\
Pool stride    & -- & 2 \\
FC size        & {[}512, 512, 512, output{]} & {[}512, 512, output{]} \\
\hline
\end{tabular}
\label{tab:architectures}
\end{table*}

\begin{table*}[h!]
\caption{Architectural details of the models used in the larger experiments. $H$ refers to the input image's height (32 for CIFAR-100 and 64 for Tiny ImageNet).}
\centering
\resizebox{\linewidth}{!}{
\begin{tabular}{lcccc}
\hline
 & VGG-9 & VGG-11 & ResNet-20 & ResNet-56 \\
\hline
Conv. channels & {[}64, 128, 256$\times$2, 512$\times$2{]} & {[}64, 128$\times$3, 256$\times$2, 512$\times$2{]} & {[}16, 16$\times$6, 32$\times$6, 64$\times$6{]} & {[}16, 16$\times$18, 32$\times$18, 64$\times$18{]} \\
Kernel sizes   & 3 & 3 & 3 & 3 \\
Strides        & 1 & 1 & 1, {[}1, 2, 2{]} at stage entry & 1, {[}1, 2, 2{]} at stage entry \\
Paddings       & 1 & 1 & 1 & 1 \\
Pool window    & $2 \times 2$ & $2 \times 2$ & global average & global average \\
Pool stride    & 2 & 2 & -- & -- \\
FC size & {[}$H\cdot2^{6}$, $H\cdot2^{6}$, output{]} & {[}$H\cdot2^{6}$, $H\cdot2^{6}$, output{]} & {[}output{]} & {[}output{]} \\
\hline
\end{tabular}
\label{tab:architectures_big}
}
\end{table*}

The architectures used in our classification experiments are detailed in Tables~\ref{tab:architectures} and~\ref{tab:architectures_big}, and are identical across all algorithms. Table~\ref{tab:dfp_hyperparams} reports the hyperparameters of the DFP networks. Importantly, the ratio of the reported learning rates should not be read as the direct timescale separation $\varphi$ of Theorem~\ref{thm:convergence}. Forward and feedback parameters are optimized with different optimizers, as previously described, whose per-step behavior affects the update differently, so $\eta_\Theta/\eta_\Psi$ does not measure the effective ratio of the realized dynamics (for instance, the ResNet-20 experiments use SGD for the feedback update with a momentum factor of 0.9). Furthermore, since DFP is initialized exactly at the feedback equilibrium, the transient terms of the tracking bound disappear, and only the lag term remains.

\begin{table*}
\caption{Hyperparameters employed for the DFP networks in our experiments.}
\vspace{1em}
\centering
\resizebox{\linewidth}{!}{
\begin{tabular}{ll|ccccc}
\toprule
\textbf{Dataset} & \textbf{Model} & $\eta_\perp$ & fb-lr & fb-decay & fw-lr & fw-decay \\
\midrule
MNIST         & MLP-4  & $2.781\mathrm{e}{-1}$ & $1.170\mathrm{e}{-4}$ & $8.220\mathrm{e}{-3}$ & $6.738\mathrm{e}{-4}$ & $8.402\mathrm{e}{-5}$ \\
Fashion-MNIST & MLP-4  & $4.439\mathrm{e}{-1}$ & $1.270\mathrm{e}{-4}$ & $5.919\mathrm{e}{-4}$ & $7.426\mathrm{e}{-4}$ & $4.752\mathrm{e}{-5}$ \\
CIFAR-10      & MLP-4  & $1.027\mathrm{e}{-3}$ & $4.371\mathrm{e}{-2}$ & $3.037\mathrm{e}{-4}$ & $5.085\mathrm{e}{-4}$ & $2.048\mathrm{e}{-3}$ \\
\midrule
MNIST         & VGG-7  & $2.361\mathrm{e}{-1}$ & $9.986\mathrm{e}{-2}$ & $2.757\mathrm{e}{-4}$ & $4.216\mathrm{e}{-4}$ & $1.237\mathrm{e}{-6}$ \\
Fashion-MNIST & VGG-7  & $4.445\mathrm{e}{-1}$ & $5.554\mathrm{e}{-4}$ & $1.695\mathrm{e}{-4}$ & $3.801\mathrm{e}{-4}$ & $2.717\mathrm{e}{-3}$ \\
CIFAR-10      & VGG-7  & $3.888\mathrm{e}{-3}$ & $1.308\mathrm{e}{-2}$ & $1.399\mathrm{e}{-3}$ & $3.614\mathrm{e}{-4}$ & $1.282\mathrm{e}{-3}$ \\
\midrule
CIFAR-100     & VGG-9  & $8.249\mathrm{e}{-2}$ & $1.007\mathrm{e}{-3}$ & $5.364\mathrm{e}{-6}$ & $2.204\mathrm{e}{-4}$ & $1.095\mathrm{e}{-4}$ \\
CIFAR-100     & VGG-11 & $1.105\mathrm{e}{-1}$ & $1.030\mathrm{e}{-3}$ & $4.512\mathrm{e}{-5}$ & $1.608\mathrm{e}{-4}$ & $8.553\mathrm{e}{-7}$ \\
Tiny ImageNet & VGG-9  & $2.104\mathrm{e}{-1}$ & $1.292\mathrm{e}{-3}$ & $1.928\mathrm{e}{-5}$ & $1.558\mathrm{e}{-4}$ & $5.775\mathrm{e}{-7}$ \\
Tiny ImageNet & VGG-11 & $9.424\mathrm{e}{-1}$ & $5.677\mathrm{e}{-4}$ & $5.330\mathrm{e}{-4}$ & $1.373\mathrm{e}{-4}$ & $1.735\mathrm{e}{-3}$ \\
\midrule
CIFAR-100     & ResNet-20 & $4.713\mathrm{e}{-4}$ & $4.648\mathrm{e}{-3}$ & $1.244\mathrm{e}{-6}$ & $7.198\mathrm{e}{-4}$ & $3.036\mathrm{e}{-3}$ \\
CIFAR-100     & ResNet-56 & $3.036\mathrm{e}{-3}$ & $1.014\mathrm{e}{-3}$ & $5.836\mathrm{e}{-3}$ & $5.406\mathrm{e}{-3}$ & $5.016\mathrm{e}{-5}$ \\
Tiny ImageNet & ResNet-20 & $2.145\mathrm{e}{-3}$ & $7.717\mathrm{e}{-4}$ & $1.963\mathrm{e}{-3}$ & $8.660\mathrm{e}{-4}$ & $3.498\mathrm{e}{-6}$ \\
Tiny ImageNet & ResNet-56 & $1.536\mathrm{e}{-4}$ & $6.220\mathrm{e}{-3}$ & $7.495\mathrm{e}{-6}$ & $9.984\mathrm{e}{-4}$ & $8.572\mathrm{e}{-3}$ \\
\bottomrule
\end{tabular}
\label{tab:dfp_hyperparams}
}
\end{table*}

\subsubsection{Implicit Conditioning of the Feedback Pathway}
\label{app:feedback-orth-norm}
\begin{figure}
  \centering
  \includegraphics[width=0.99\textwidth]{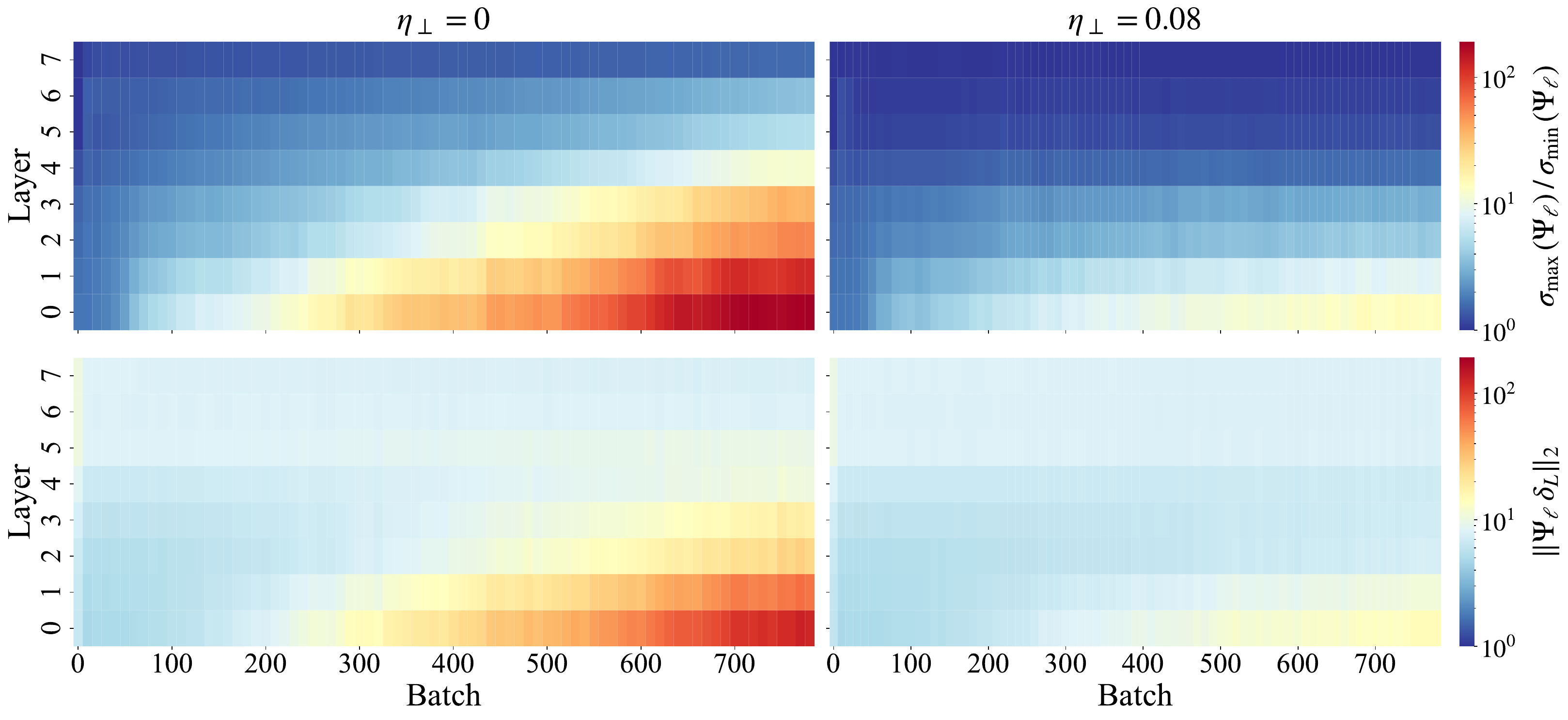}
    \caption{The first row shows the ratio between the maximum and minimum singular values of each feedback matrix of a VGG-9 network trained for one epoch on CIFAR-100. When the orthogonality loss is not applied (first column), the ratio varies wildly across layers. Applying the orthogonality loss (second column), instead, keeps the ratio substantially more uniform across layers. The second row shows the norm of the projected gradient for the previously described scenarios, with each column mirroring the behavior of the singular-value ratio of the associated feedback matrices.}
\label{fig:feedback_diag}
\end{figure}

As mentioned in Section~\ref{sec:method}, \Eqref{eq:psi_star} can result in a degenerate singular value spectrum, with many values vanishing and a tail growing large \citep{saxe2014exact}. This behavior is illustrated in Figure~\ref{fig:feedback_diag} for a VGG-9 network trained for one epoch on CIFAR-100. The first row shows the ratio of the maximum and minimum singular values of each feedback matrix, when the orthogonality loss is either applied or not. When $\eta_\perp=0$, the feedback matrices' singular spectrum is left free to evolve unconstrained, and even with orthogonal initialization of the network, it diverges to very large ratios throughout learning. When instead the orthogonality loss is applied ($\eta_\perp=0.08$), the spectrum of $\Psi_\ell$ is implicitly penalized for growing large ratios, and this is reflected by the more uniform ratio values across layers. The second row shows how this affects the norm of the projected gradient. Each column mirrors the behavior of the singular-value ratio of the associated feedback matrices, delivering gradients with a largely varying magnitude when the orthogonality loss is not applied and with a more uniform one when it is applied. This in turn affects learning, resulting in less stable and poorer performance when the orthogonality loss is not applied, as shown in Table~\ref{tab:orth_freq}.

\subsubsection{Parallelization Setup}
\label{app:parall}
Following Algorithm~\ref{alg:dfp}, since the feedback updates are layer-independent, we stack the per-layer matrices along an additional batch-like dimension so that a single batched matrix multiplication computes the terms for all layers at once (the same applies to additions and subtractions). The same approach is used for the forward weight updates and the feedback error projection. The PyTorch framework allows computing batched matrix multiplications via \texttt{torch.bmm()}, removing the need for loops and their associated kernel-launch overhead, allowing the GPU to process layers concurrently. Importantly, \texttt{torch.bmm()} does not guarantee fully parallel execution across layers. Thus, our results should be interpreted as a lower bound on the actual speedup that DFP can achieve over BP in this setting. Across multiple GPUs, BP is data-parallel, while DFP leverages its locality through pipelined model parallelism. 

BP is distributed via \texttt{DistributedDataParallel}, which reduces the gradients, overlapping with the backward pass as the latter proceeds. This is complemented by a ZeRO-style sharded optimizer \citep{rajbhandari2020zero}, where parameters and gradients reside in flat buffers, with each GPU updating only its own contiguous shard, and a single in-place all-gather rebuilds the full parameter set. 

DFP instead relies on a forward-pipelined model parallelism. Each GPU owns a contiguous slice of layers, with the first GPU also owning the input layer and the last one the output layer. Only the owned forward and feedback weights are stored, along with the optimizer states of its own slice. The global batch is split into four micro-batches, to match the global batch size of data-parallel BP. Here, each micro-batch is pipelined through the GPUs, with each GPU sending the activities of its last layer to the next one. The last GPU computes the output error, which is then broadcast to all GPUs, as it is the only information each layer needs from the output. At the beginning of each step, the feedback matrices are updated locally, and then the first-layer feedback matrix is exchanged with the previous GPU in the sequence. This communication is overlapped with the forward pass. After the latter, while the error is broadcast, each GPU also computes the orthogonality term for its locally owned layers, depending only on locally available weights and requiring no communication. The stored activities are then used to compute the forward-weight gradients of the owned layers over the global batch in a single batched matrix multiplication. The orthogonality gradient is finally added in place, and the optimizer updates only the owned layers.

For both DFP and BP, the update computations are compiled, reducing the kernel-launch overhead and yielding cleaner timing measurements. To ensure a fair comparison, each epoch is timed between two synchronization barriers (\texttt{torch.distributed.barrier()} followed by \texttt{torch.cuda.synchronize()}, the former only in the multi-GPU case). All batches are preloaded to device memory beforehand. The experiments run on both one and four H100 NVIDIA GPUs with a local batch size of 256 (1024 globally on four GPUs and 256 on a single GPU).

\subsection{Additional Results}
\label{app:add_results}

\subsubsection{Classification Experiments}
\label{app:add_classification}

Table~\ref{tab:top5_complex} shows the top-5 test accuracy for the same experiments as in Table~\ref{tab:results_more_complex}. Also for this scenario, DFP consistently outperforms its baseline (DFA) and the current state of the art (GrAPE), surpassing the latter by $11.2$ percentage points in the most favorable setting, and by $2.3$ percentage points in the most complex one. Interestingly, on three of the four VGG settings, it performs on par with or even surpasses BP, suggesting that the approximated update might implicitly act as a regularizer.
\begin{table*}
\centering
\caption{Top-5 test accuracy (mean $\pm$ std over five seeds) from experiments in Table~\ref{tab:results_more_complex}.}
\setlength{\tabcolsep}{3pt}
\resizebox{\linewidth}{!}{
\begin{tabular}{l cccccccc}
\toprule
\% Accuracy & \multicolumn{4}{c}{CIFAR-100} & \multicolumn{4}{c}{Tiny ImageNet} \\
Method & VGG-9 & VGG-11 & ResNet-20 & ResNet-56 & VGG-9 & VGG-11 & ResNet-20 & ResNet-56 \\
\midrule
BP    & 84.15$^{\pm0.22}$ & 85.35$^{\pm0.24}$ & 90.72$^{\pm0.19}$ & 92.19$^{\pm0.49}$ & 63.90$^{\pm0.40}$ & 65.67$^{\pm1.12}$ & 77.80$^{\pm0.15}$ & 81.10$^{\pm0.30}$ \\
\midrule
DFA   & 68.45$^{\pm0.49}$ & 65.91$^{\pm0.33}$ & 43.88$^{\pm1.19}$ & 37.17$^{\pm1.03}$ & 49.16$^{\pm0.49}$ & 48.59$^{\pm0.33}$ & 28.31$^{\pm0.87}$ & 24.40$^{\pm0.90}$ \\
GrAPE & 76.69$^{\pm0.63}$ & 77.85$^{\pm0.54}$ & 66.08$^{\pm0.68}$ & 66.86$^{\pm0.99}$ & 64.74$^{\pm0.04}$ & 60.46$^{\pm0.68}$ & 46.60$^{\pm1.55}$ & 46.67$^{\pm0.55}$ \\
\textbf{DFP} & \textbf{84.11}$^{\boldsymbol{\pm0.22}}$ & \textbf{83.27}$^{\boldsymbol{\pm0.33}}$ & \textbf{71.62}$^{\boldsymbol{\pm0.70}}$ & \textbf{68.75}$^{\boldsymbol{\pm0.98}}$ & \textbf{70.26}$^{\boldsymbol{\pm0.35}}$ & \textbf{71.70}$^{\boldsymbol{\pm0.37}}$ & \textbf{53.45}$^{\boldsymbol{\pm1.20}}$ & \textbf{48.97}$^{\boldsymbol{\pm2.75}}$ \\
\bottomrule
\end{tabular}}
\label{tab:top5_complex}
\end{table*}

\begin{figure*}
  \centering
  \includegraphics[width=0.99\textwidth]{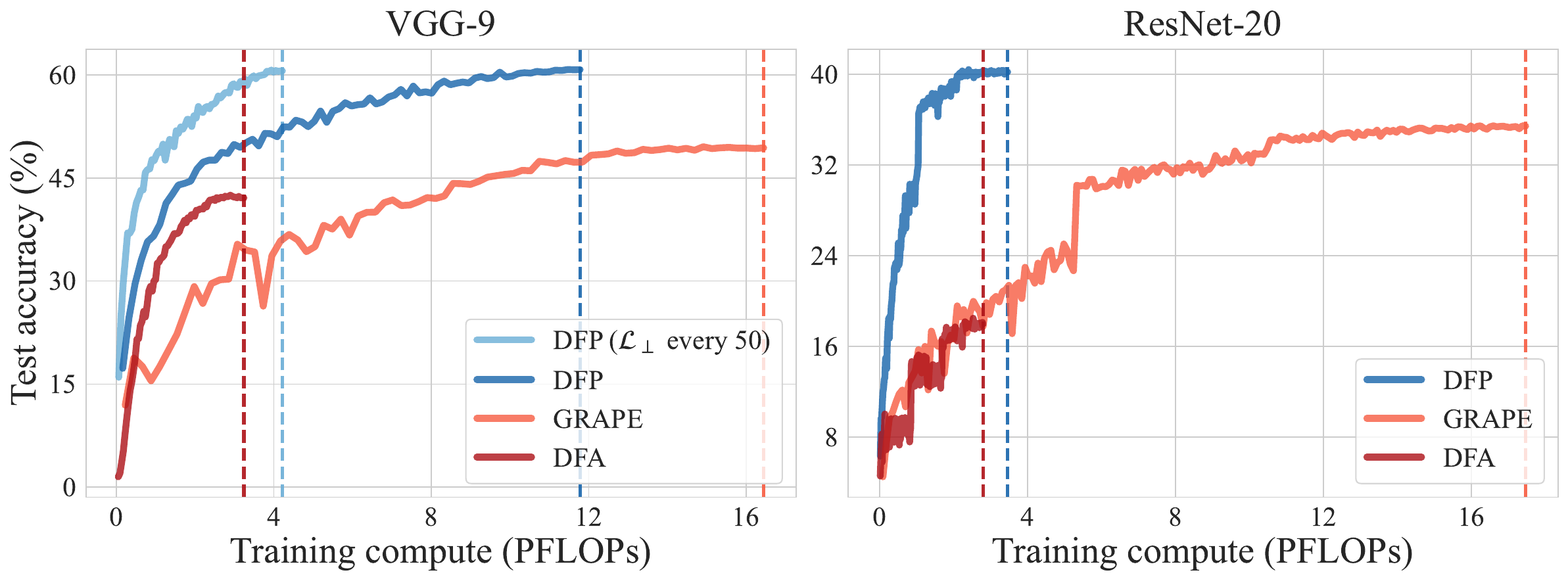}
    \caption{Test accuracy vs training FLOPs for VGG-9 and ResNet-20 networks trained on CIFAR-100 with DFA (red), GrAPE (orange) and DFP (blue). On VGG-9, we additionally report DFP with the orthogonality loss applied every $50$ updates (light blue). Dashed vertical lines mark the total FLOPs used for the full training.
    For a given FLOPs budget, DFP consistently outperforms all the other evaluated methods.}
\label{fig:acc_vs_flops}
\end{figure*}

Since the final test accuracy in the absolute sense does not take into account the compute required, we explored it as a function of training FLOPs for the BP-free algorithms in Table~\ref{tab:results_more_complex}. Figure~\ref{fig:acc_vs_flops} illustrates test accuracy as a function of training FLOPs for VGG-9 and ResNet-20 networks trained on CIFAR-100. The networks are trained with DFA (red), GrAPE (orange) and DFP (blue), in the same settings and with the same hyperparameters used to generate Table~\ref{tab:results_more_complex}. We can see how DFP is compute-superior to every method explored, as for the same given FLOPs budget it drastically outperforms DFA and GrAPE, especially in the ResNet-20 experiment. These experiments evaluate the orthogonality loss of DFP at every update, therefore representing its most expensive scenario. On VGG-9, DFP requires $3.6\times$ the training FLOPs of DFA, due to the wider MLP head of this architecture compared to ResNet-20. We therefore also report DFP with the orthogonality loss applied every $50$ updates (light blue) for VGG-9, using the corresponding configuration of Table~\ref{tab:orth_freq}. In this scenario, the final accuracy is preserved while the FLOPs ratio between DFP and DFA becomes much lower, close to its value for the ResNet-20 experiment. Interestingly, while GrAPE reaches a higher final accuracy than DFA, most of this advantage comes from its larger compute. Within the FLOPs that DFA uses for its full training, delimited by the red vertical dashed line, GrAPE remains below DFA on VGG-9 and only marginally above it on ResNet-20.

\subsubsection{Parallelization Experiments}
\label{app:add_parall}

\begin{figure*}
  \centering
  \includegraphics[width=0.99\textwidth]{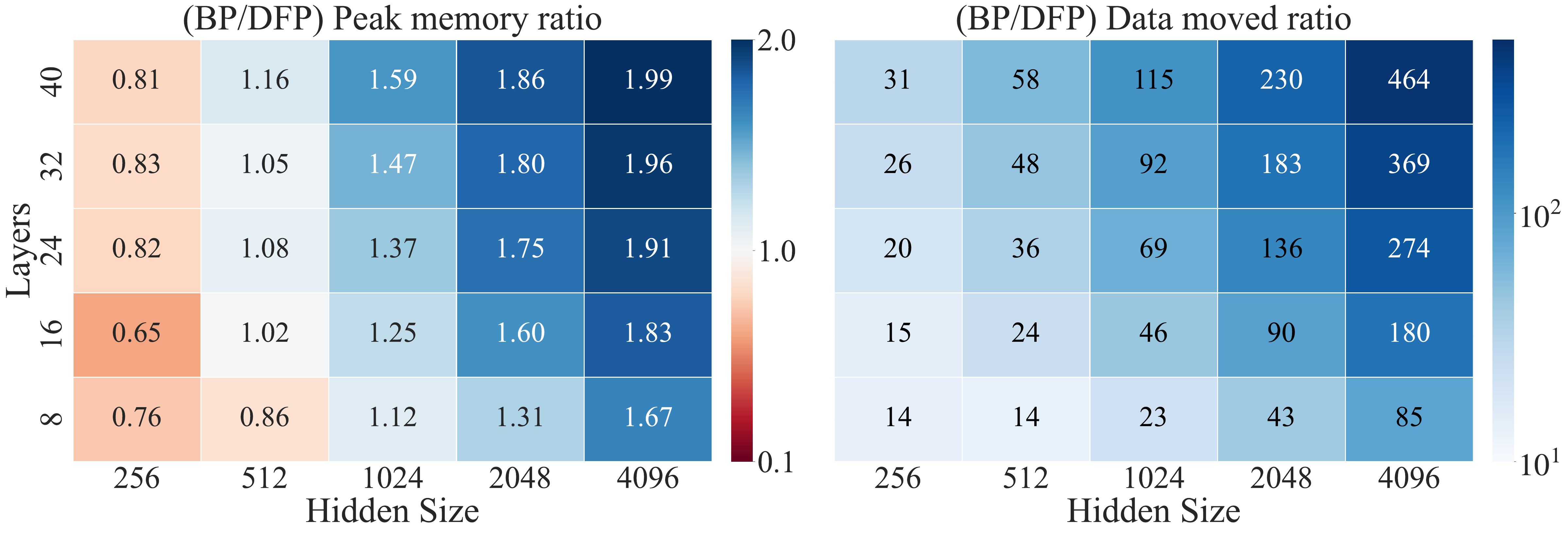}
    \caption{Peak memory ratio (left) and data moved ratio (right) of data-parallel BP to model-parallel DFP, with values above $1$ indicating DFP is more efficient, for an MLP trained on MNIST on four H100 GPUs. The peak memory is the maximum reached across the four GPUs, while the data moved is the sum of the bytes sent by all GPUs in one epoch. DFP reaches up to $2\times$ lower peak memory and up to $464\times$ less data moved than BP at the largest settings.}
\label{fig:mem_bandwidth_ratio}
\end{figure*}

Following the analysis on the parallel implementation, we now discuss further results concerning the multi-GPU implementation. Figure~\ref{fig:mem_bandwidth_ratio} shows the BP-to-DFP ratios of peak memory (first column) and data moved (second column). The peak memory is the maximum across the four GPUs, measured over one additional epoch run after the timed ones with \texttt{torch.cuda.max\_memory\_reserved()}. This quantity covers all the memory held by PyTorch on each GPU, including the tensors in use, the memory pools of the compiled graphs, and cached blocks, and should therefore be read as an upper bound on the memory actually required. As we can notice, the model-parallel implementation of DFP is less memory-efficient at the smallest widths. In these settings, the parameters and optimizer states saved by sharding are outweighed by costs that do not scale with the model size, such as the activities stored for the whole global batch or the pipeline communication buffers. As the width increases, model parallelism starts to pay off, achieving up to $2\times$ lower peak memory compared to data-parallel BP. The data moved, in the second column, is instead the sum of the bytes sent by all four GPUs per epoch, measured through the NVLink hardware counters, as the data sent by one GPU are the data received by another one. Here, the model-parallel implementation of DFP is substantially more efficient, as the amount of data exchanged is independent of the model depth, unlike BP. The only data exchanged by DFP are the boundary feedback matrices and activations, and the output error, which scale only with the network width and the batch size. For BP, instead, the data moved also depends on the depth, resulting in $464\times$ more data moved per epoch in the widest and deepest scenario.

\begin{figure*}
  \centering
  \includegraphics[width=0.99\textwidth]{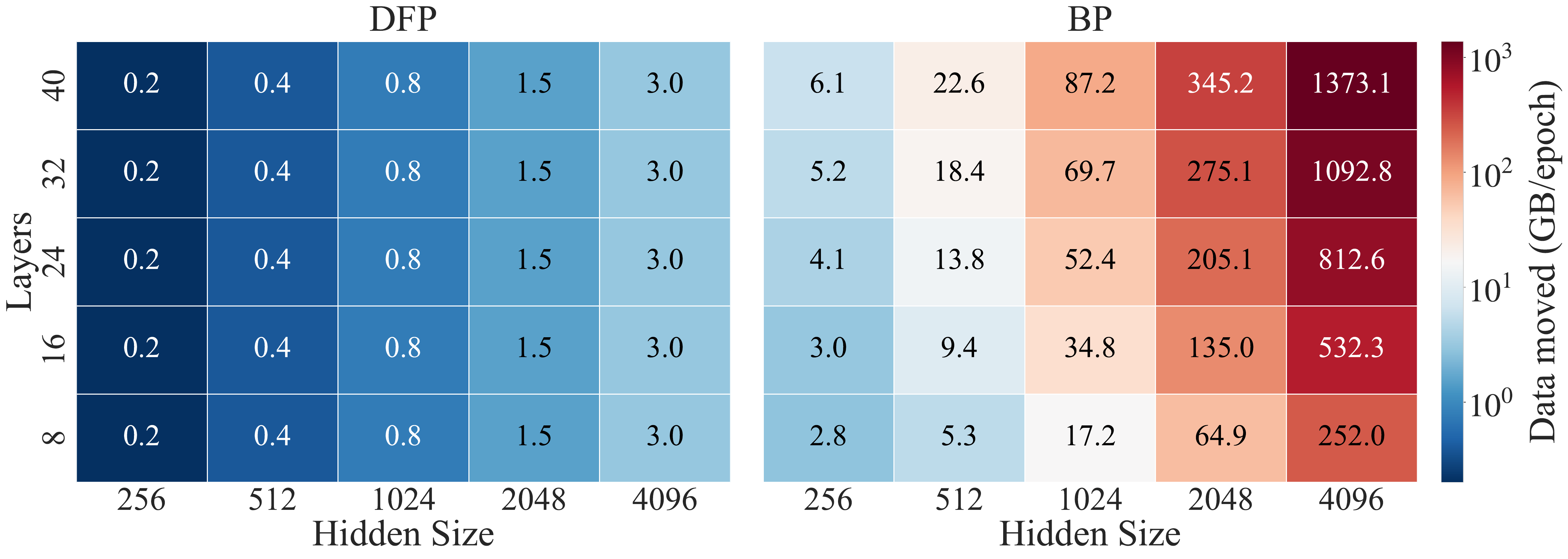}
    \caption{Data moved per epoch, summed across four H100 GPUs, for model-parallel DFP (left) and data-parallel BP (right), for an MLP trained on MNIST. Data movement in DFP is constant in depth and grows linearly in width, while in BP it grows linearly in depth and quadratically in width.}
\label{fig:bandwidth}
\end{figure*}

Figure~\ref{fig:bandwidth} shows explicitly how locality affects the data movement. In the computational sense, locality is intended as each layer being updated using only information at the layer itself or at directly connected ones \citep{nokland2016direct,mostafa2018deep,ororbia2023brain}. In model-parallel DFP, each GPU only receives the activities of the last layer on the previous GPU, the boundary feedback matrix from the next one, and the output error from the last GPU. For a fixed batch size and network width, these exchanges are independent of the network depth, as shown in the first column. The second column instead shows that data-parallel BP exhibits the opposite behavior. Since each GPU hosts a copy of the model, the GPUs have to exchange all the gradients, whose size grows linearly with the network depth and quadratically with its width. As a result, the gap widens as the network grows, with BP moving up to $464\times$ more data per epoch than DFP in the largest setting.

\begin{figure*}
  \centering
  \includegraphics[width=0.99\textwidth]{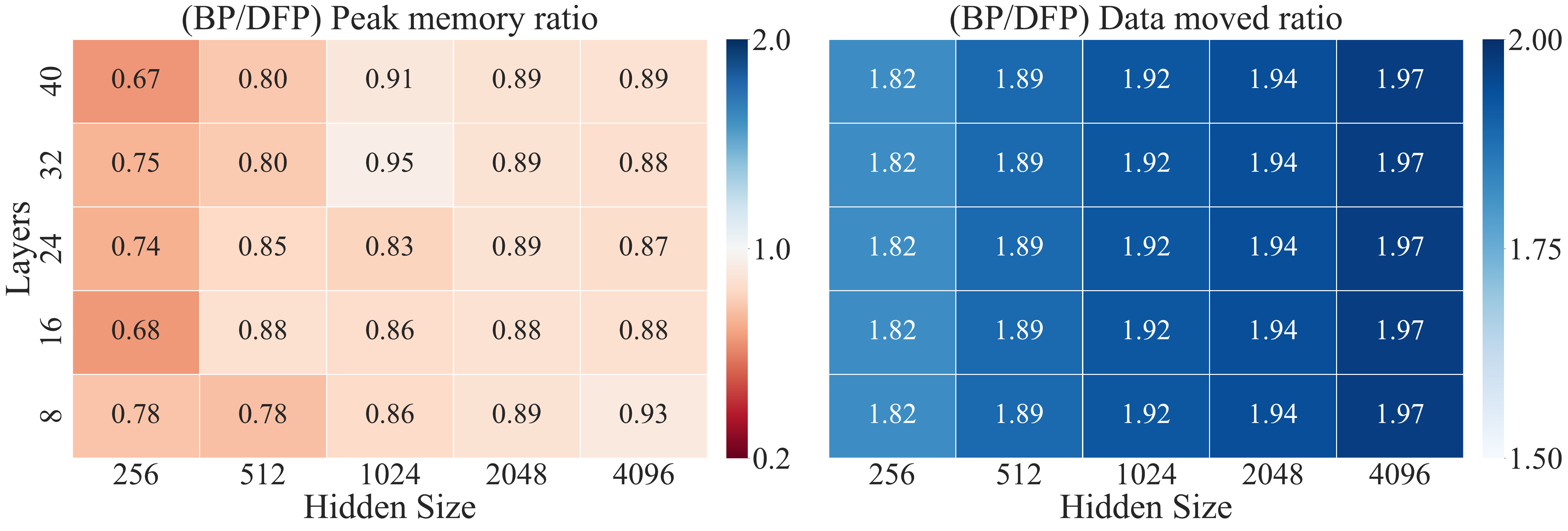}
    \caption{Peak memory ratio (left) and data moved ratio (right) of BP to DFP, both model-parallel, with values above $1$ indicating DFP is more efficient, for an MLP trained on MNIST on four H100 GPUs. The peak memory is the maximum reached across the four GPUs, while the data moved is the sum of the bytes sent by all GPUs in one epoch. DFP has a higher peak memory due to its additional buffers and parameters, but moves up to $2\times$ less data than BP at the largest settings.}
\label{fig:mem_bandwidth_ratio_mp_bp}
\end{figure*}

However, model parallelism can also be applied to BP. In this setting, it moves significantly less data as well, as it exchanges only boundary information, and exhibits lower memory peaks, since each GPU no longer needs to store the entire model. We compare the peak memory and data movement of model-parallel BP and DFP in Figure~\ref{fig:mem_bandwidth_ratio_mp_bp}. Here, DFP consistently exhibits a higher peak memory, as each shard has to store, in addition to the forward weights, the feedback connections and the orthogonality loss buffers. Regarding data movement, however, DFP remains more efficient thanks to its update locality. While BP also has to exchange boundary gradients between GPUs in the backward pass, DFP only sends the output error and the boundary feedback matrices, which live in a lower-dimensional space, resulting in up to $2\times$ less data moved.

\begin{figure*}
  \centering
  \includegraphics[width=0.99\textwidth]{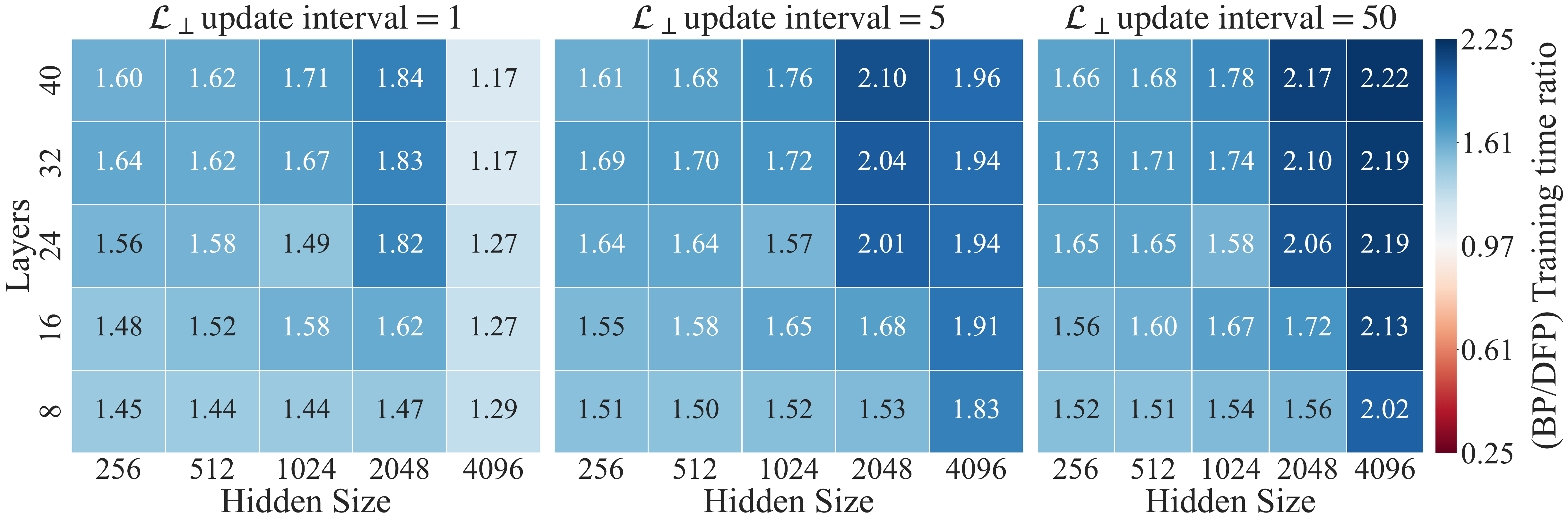}
    \caption {Training time ratio of model-parallel BP to model-parallel DFP (values above $1$ indicate DFP is faster) for an MLP trained on MNIST, with both methods running on four H100 GPUs, averaged over $5$ epochs. Each matrix corresponds to a different $\mathcal{L}_\perp$ update interval, spanning once every $1$, $5$, and $50$ batches. DFP trains faster than BP in all evaluated settings, reaching up to a $2.2\times$ speedup.}
\label{fig:mp_bp_vs_mp_dfp}
\end{figure*}

The additional data movement in the backward pass is not the only limitation of model-parallel BP. It also keeps the GPUs idle during the backward pass, as, similarly to the forward pass, each GPU has to wait for the gradients of the next one. DFP, thanks to its direct feedback connections, does not suffer from this issue, as it is not subject to the backward locking described in Section~\ref{sec:intro}. This results in speedups at every evaluated size, as shown in Figure~\ref{fig:mp_bp_vs_mp_dfp}, where both methods run on four GPUs. While the highest speedup of DFP in this setting decreases to $2.2\times$, unlike in Figure~\ref{fig:ratio}, DFP is now faster in every evaluated configuration, with a minimum speedup of $1.5\times$ already for an orthogonality interval of $5$. Furthermore, DFP's advantage compared to BP in this scenario is expected to grow with the number of GPUs. In model-parallel BP, the idle time increases linearly with the number of GPUs in both the forward and the backward pass, as activations and gradients have to traverse all the stages sequentially. In DFP, this only holds for the forward pass, as the output error is sent to all GPUs in parallel.
\end{document}

%% file: math_commands.tex
\usepackage{amsmath,amsfonts,bm}

\def\eqref#1{equation~\ref{#1}}
\def\Eqref#1{Equation~\ref{#1}}
\def\1{\bm{1}}

\DeclareMathAlphabet{\mathsfit}{\encodingdefault}{\sfdefault}{m}{sl}
\SetMathAlphabet{\mathsfit}{bold}{\encodingdefault}{\sfdefault}{bx}{n}

\DeclareMathOperator{\Tr}{Tr}